\documentclass{article}

\usepackage{iclr2027_conference}
\iclrfinalcopy  %

\usepackage{times}
\usepackage[utf8]{inputenc}
\usepackage[T1]{fontenc}
\usepackage{url}
\usepackage{graphicx}
\usepackage{booktabs}
\usepackage{wrapfig}
\usepackage{array}
\usepackage{amsmath}
\usepackage{amssymb}
\usepackage{amsthm}
\usepackage{algorithm}
\usepackage[noEnd=true, indLines=true, italicComments=false, commentColor=tzAlgCom,
            beginComment={//~}, endComment={}]{algpseudocodex}
\usepackage[table]{xcolor}  %
\usepackage{fvextra}       %
\usepackage[most]{tcolorbox}  %
\usepackage{xspace}
\usepackage[hidelinks]{hyperref}

\title{\method{}: Placement-Aware Teacher \\ Hinting for Data-Scarce Multi-Turn Agents}

\author{%
Shubhashis Roy Dipta$^{1}$\thanks{Work done during an internship at Amazon Alexa AI.}\quad\, Xiaohu Xie$^{2}$\quad Daniel Bis$^{2}$\quad Lichao Wang$^{2}$\quad Benjamin Z. Yao$^{2}$\\
$^{1}$University of Maryland, Baltimore County\quad $^{2}$Amazon Alexa AI
}

\newcommand{\method}{\textsc{\mbox{Path-GRPO}}\xspace}
\newcommand{\methodfull}{\textbf{P}lacement-\textbf{A}ware \textbf{T}eacher \textbf{H}inting with \textbf{GRPO}}
\newtheorem{proposition}{Proposition}

\newcommand{\noarm}{$-$}
\definecolor{tzBlueFill}{RGB}{232,246,252}
\definecolor{tzGrayFill}{RGB}{243,243,243}
\definecolor{tzGrayLine}{HTML}{CCCCCC}
\definecolor{tzOurs}{HTML}{104281}
\newcommand{\oursrow}{\rowcolor{tzBlueFill}}
\newcommand{\blockrow}{\rowcolor{tzGrayFill}}

\definecolor{tzAlgCom}{HTML}{4A6B8A}
\algrenewcommand{\algorithmicrequire}{\textbf{Input:}}
\algrenewcommand{\algorithmicensure}{\textbf{Output:}}

\definecolor{tzUp}{HTML}{104281}
\definecolor{tzDown}{HTML}{B03030}
\newcommand{\gain}[1]{{\footnotesize\color{tzUp}$+#1$}}
\newcommand{\loss}[1]{{\footnotesize\color{tzDown}$-#1$}}
\newcommand{\tie}[1]{{\footnotesize$#1$}}

\begin{document}
\maketitle
\suppressfloats[t]
\begingroup
\raggedbottom
\setlength{\textfloatsep}{8pt plus 2pt minus 2pt}
\setlength{\floatsep}{6pt plus 2pt minus 2pt}
\setlength{\intextsep}{8pt plus 2pt minus 2pt}
\makeatletter
\g@addto@macro\normalsize{\setlength\abovedisplayskip{4pt plus 2pt minus 2pt}\setlength\belowdisplayskip{4pt plus 2pt minus 2pt}\setlength\abovedisplayshortskip{0pt plus 2pt}\setlength\belowdisplayshortskip{3pt plus 2pt minus 1pt}}
\def\paragraph{\@startsection{paragraph}{4}{\z@}{0.6ex plus 0.3ex minus .2ex}{-1em}{\normalsize\bf}}
\makeatother
\normalsize

\begin{abstract}
Training a language-model agent with reinforcement learning (RL) is hard when training tasks are few and most attempts fail. With so few tasks, a supervised warm start before RL has little to learn from. Group-relative methods such as GRPO learn from reward differences within a group of attempts, so a group in which every attempt fails gives no learning signal. Most existing hint methods for such groups study single-turn reasoning, where the hint can only go in the prompt. In a multi-turn agent, a hint can enter at any turn, so where it enters becomes a design choice. We introduce \method{} (\methodfull{}). When every attempt fails, a teacher chooses a restart turn, reads the reference solution, and writes an \emph{insight} that explains how to find the answer. The policy retries from that turn, and we remove the insight before the update (\emph{stripping}), so that the update sees the same inputs as evaluation, where the policy gets no help. With only $90$ AppWorld tasks and $45$ TravelPlanner queries, \method{} improves over GRPO at both $4$B and $9$B, on AppWorld Test-Challenge scenario goal completion ($+13.2$ and $+9.2$ points) and TravelPlanner leaderboard test success ($+29.1$ and $+4.5$). Our extensive ablations show that placement matters: on the main metrics, placing the insight at a teacher-chosen restart turn scores higher than placing it in the prompt or at a random turn. For these turn-level retries, both stripping the insight and letting the insight-generator teacher read the reference solution also yield higher scores on these metrics.
\end{abstract}

\vspace{-2mm}
\section{Introduction}
\label{sec:intro}
\vspace{-1.5mm}

\begin{figure}[t]
\centering
\setlength{\abovecaptionskip}{3pt}
\includegraphics[width=0.78\linewidth]{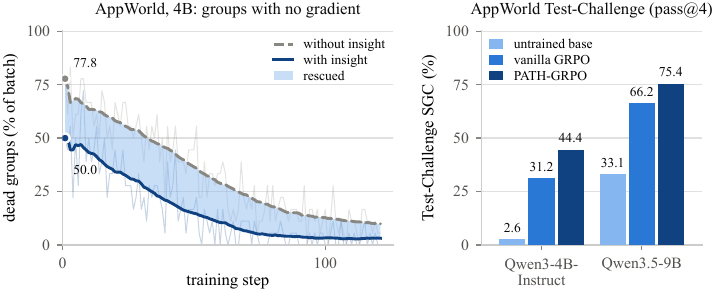}
\caption{Dead groups and scenario goal completion (SGC) on AppWorld. \emph{Left:} Share of dead groups during one \method{} run, with $18$ groups per step and $8$ unguided attempts per group before any retry. The ``with insight'' curve counts groups that stay dead after their guided retries. The shaded band shows the rescued groups. \emph{Right:} Test-Challenge SGC from Table~\ref{tab:main}.}
\label{fig:teaser}
\vspace{-3pt}
\end{figure}

An LLM agent does more than answer a question: it chooses tools, uses what they return, and keeps acting until the task is done. Benchmarks such as AppWorld~\citep{trivedi2024appworld} and TravelPlanner~\citep{xie2024travelplanner} check whether these interactions succeed. The harder question is how to train the agent's policy when most attempts fail and training data is scarce. We study this question with only \textbf{90} training tasks in AppWorld and \textbf{45} queries in TravelPlanner. With many demonstrations or successful attempts, a common recipe is supervised fine-tuning (SFT) or rejection-sampling fine-tuning (RFT) followed by Group Relative Policy Optimization (GRPO)~\citep{shao2024deepseekmath}. With so few tasks, these warm starts have little to learn from: on TravelPlanner, the base policy succeeds only once in $2{,}880$ attempts (Section~\ref{sec:main-results}).

Without a useful warm start, GRPO must learn from the policy's own attempts, and most of them fail. GRPO compares several attempts at the same task and rewards those that do better than the group average. If every attempt fails, none is better than the others, and the task contributes no gradient. We call this a \emph{dead group}. In the first training step of our AppWorld run (with \texttt{Qwen3-4B-Instruct-2507}), all eight initial attempts fail in $77.8\%$ of groups (Figure~\ref{fig:teaser}, left). Such a group does not show that the task is impossible, only that no sampled attempt succeeded.

One way to create the missing reward difference is to guide another attempt at the task. We say a dead group is \emph{rescued} when such a guided retry succeeds. NuRL~\citep{chen2025nurl} supplies abstract hints derived from the final answer, including hints from a stronger teacher, and LTE~\citep{tang2025lte} lists the policy's earlier wrong answers as a hint. Both were designed for single-turn reasoning, where the hint can only be added to the prompt. Methods for multi-turn agents also use guided retries, with external help or with restarts from a chosen turn~\citep{da2025agentrlvr,shi2026r3l,liu2026toolanchor}. In a multi-turn agent, the teacher's guidance, which we call an \emph{insight}, can enter at any turn, and this raises two questions. Where should it enter: at the start of a new attempt (\emph{global placement}), at a later turn after the earlier actions are replayed (\emph{turn-level placement}), or both (\emph{stacked placement})? And should it stay in the history used to calculate the training loss, even though the policy will see no insight at evaluation?

We introduce \method{}, which answers both questions within one training procedure (Section~\ref{sec:method}). When all initial attempts at a task fail, a teacher with fixed weights reads the failed interaction and its verifier feedback, and chooses a \emph{restart turn} for each retry. In a separate call, the teacher reads the reference solution and writes an insight that explains how to find the correct result. The policy retries from the restart turn with the insight. Like LTE, we then remove the insight before the update, a step we call \emph{stripping}, so that the update sees what the policy will see at evaluation. For example, if every attempt at a Venmo task requests money from all lunch attendees, including those who already paid, a turn-level insight at that step can say: ``Before sending requests, check which attendees have already paid you.'' It names no person, amount, or API. Appendix~\ref{sec:app-qualitative} shows real insights logged during training. Our central finding is that in a multi-turn agent, where the insight enters and whether it stays in the update strongly affect how much the policy learns.

We train $4$B and $9$B models on both benchmarks. Our primary metrics are scenario goal completion (SGC) on AppWorld Test-Challenge and final success on TravelPlanner. Our contributions:
\begingroup
\setlength{\topsep}{3pt}
\setlength{\partopsep}{0pt}
\setlength{\leftmargini}{2.8em}
\begin{itemize}
\setlength{\itemsep}{2pt}
\setlength{\parsep}{0pt}
\setlength{\parskip}{0pt}
  \item \textbf{Teacher-guided RL for data-scarce multi-turn agents.} We train \method{} from public checkpoints, with no supervised stage. One configuration outperforms GRPO, supervised warm starts followed by GRPO, and our adaptations of NuRL and LTE on both benchmarks' held-out tests at both scales (Table~\ref{tab:main}). It also beats teacher-free branching (Appendix~\ref{sec:app-branching}). At $4$B, the smaller Claude Haiku 4.5 keeps most of the gain over GRPO (Table~\ref{tab:placement}).
  \item \textbf{Where and how the teacher should intervene.} In extensive ablations under the same stripping procedure, turn-level placement scores higher than global or stacked placement on both primary metrics. A teacher-chosen restart turn also scores higher than a random or midpoint turn, and for turn-level retries, stripping scores higher than keeping the insight. On AppWorld, global and turn-level insights rescue similar shares of dead groups, yet lead to very different final scores (Section~\ref{sec:placement-results}, Table~\ref{tab:placement}). With the text fixed, the chosen turn rescues $27.5\%$ of AppWorld dead groups, against $8.0\%$ in the prompt (Table~\ref{tab:app-replay}).
  \item \textbf{Insights from the reference solution.} NuRL and LTE build hints from a final answer or from the policy's own mistakes. In our multi-turn tasks, insights written from the full reference solution score higher, by $2.5$ points on AppWorld and $10.2$ points on TravelPlanner (Table~\ref{tab:placement}).
\end{itemize}
\endgroup

\vspace{-2mm}
\section{Background}
\label{sec:background}
\vspace{-1.5mm}

\paragraph{Learning from a group of attempts.}
GRPO~\citep{shao2024deepseekmath} samples $K$ trajectories for the same task $x$ and compares their verifier rewards $r_i=R(\tau_i)$. It assigns each trajectory the advantage
\begin{equation}
A_i \;=\; \frac{r_i - \mathrm{mean}(r_{1:K})}{\mathrm{std}(r_{1:K}) + \delta},
\label{eq:grpo-advantage}
\end{equation}
where $\mathrm{std}$ is the sample standard deviation and $\delta$ keeps the denominator positive. A positive advantage favors the trajectory's assistant tokens, while a negative advantage discourages them. If all rewards are equal, every advantage is zero. A dead group therefore supplies no reward-driven update. A single successful attempt is enough to give the group the reward difference it lacked.

\paragraph{Resuming an interaction.}
A trajectory $\tau=(a_1,u_1,\dots,a_n,u_n)$ contains assistant turns $a_s$ and the environment observations $u_s$ that follow them. To resume before turn $k$, we re-execute the earlier actions to restore the environment, retain their original messages, and generate new turns from $k$ onward. We write $o_{i,t}$ for token $t$ of trajectory $i$ (an assistant token) and $H_{i,t}$ for the history before that token. This history contains the task prompt, all preceding assistant text and observations in their original order, and the earlier text of the current turn. The observations help predict later actions, but they are not training targets because the environment produces them, not the policy.

\vspace{-2mm}
\section{\method{}}
\label{sec:method}
\vspace{-1.5mm}

\method{} gives the policy another chance to solve a task when its initial attempts all fail. The teacher helps it generate these retries, but our goal is a policy that can later act without that help. We therefore specify both where the insight enters the interaction and how the resulting trajectories enter training. Figure~\ref{fig:placements} shows the placement choices, and Algorithm~\ref{alg:pathgrpo} gives one training cycle.

\vspace{-2mm}
\subsection{When and How to Request an Insight}
\label{sec:method-insight}
\vspace{-1mm}
For each task, we reserve a total budget of $K$ trajectories. We first sample $K/2$ of them from $\pi_{\theta_{\mathrm{old}}}$, without guidance. We score these attempts with the binary verifier $R$. If at least one succeeds, we sample the other half without guidance as well. If all fail, we use teacher guidance for the remaining attempts. We keep all $K$ trajectories in the final group $G^+(x)$, including failed retries. A successful retry can then receive a higher reward than the original failures. When a teacher call fails or provides no usable guidance, we sample a fresh attempt without an insight in place of that retry.

For turn-level retries, the teacher makes two separate calls. In the first call, the \emph{selector}, the teacher reads the task, the failed interaction, and the verifier feedback. We ask it to return the turn where the agent made the commitment that caused the failure: the action or decision that locked the agent onto a path where the failed checks cannot be satisfied. The selector does not see the reference solution. In the second call, the \emph{writer}, the teacher also receives the reference solution. We ask it to explain how the policy should find the correct result at the restart turn. The resulting insight should identify the wrong subgoal and give a procedure for inspecting or comparing the policy's own observations. The prompt forbids copying names, fields, or values from the solution. An insight that states the answer would let the policy copy it without learning how to find it, much as a student who is given the answer cannot solve the problem alone at test time. On TravelPlanner, both calls also receive the candidate pool: the benchmark's searchable data for the trip, such as flights, hotels, restaurants, and attractions. We ablate both choices in Section~\ref{sec:placement-results}: a selector that also reads the reference solution, and a writer that does not (Appendix~\ref{sec:app-placement}). Appendix~\ref{app:prompts} gives the full prompts.

\vspace{-2mm}
\subsection{Where the Insight Is Placed}
\label{sec:method-placement}
\vspace{-1mm}
\begin{figure}[t]
\centering
\setlength{\abovecaptionskip}{3pt}
\includegraphics[width=\linewidth]{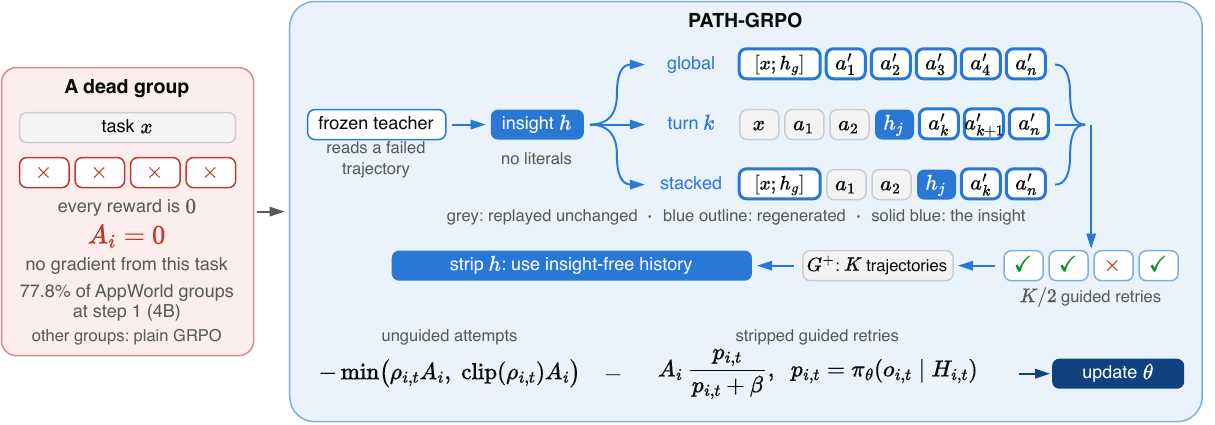}
\caption{The three placement strategies in one training cycle, assuming that stripping succeeds. The label ``no literals'' refers to the writer prompt, which forbids copying solution names, fields, or values. Section~\ref{sec:method-loss} explains the update and what happens when stripping fails.}
\label{fig:placements}
\vspace{-1pt}
\end{figure}

An insight can guide a fresh attempt or a retry that keeps part of the failed interaction. We compare three strategies:
\begingroup
\setlength{\topsep}{3pt}
\setlength{\partopsep}{0pt}
\setlength{\leftmargini}{2.8em}
\begin{itemize}
\setlength{\itemsep}{2pt}
\setlength{\parsep}{0pt}
\setlength{\parskip}{0pt}
  \item \textbf{Global.} The teacher diagnoses the failed attempts and combines its diagnoses into one shared insight $h_g$. We add $h_g$ to the task prompt. The policy then generates a new trajectory from the start. We write $[x;h_g]$ for this injection. The notation does not fix the order of the messages.
  \item \textbf{Turn-level.} The teacher writes a separate insight $h_j$ for a restart turn $k_j$. We replay the earlier actions to restore the environment, keep their original messages, and insert the insight before generating the remaining turns. The replayed turns still count toward the maximum number of turns per attempt, like the original rollouts.
  \item \textbf{Stacked.} We provide both the global insight and a separate turn-level insight. The policy sees both and generates the turns from the restart turn onward. The replayed turns stay fixed.
\end{itemize}
\endgroup
Our guidance configuration asks the teacher to choose the restart turn. The ablations instead pick a random turn or the midpoint turn of the failed trajectory (Appendix~\ref{app:prompt-kselect}). Each placement uses its own diagnosis, so the insight text also differs, and we compare complete strategies.

\vspace{-2mm}
\subsection{Mixed-Policy Optimization with Stripping}
\label{sec:method-loss}
\vspace{-1mm}
The final group contains attempts generated with and without guidance. We calculate their advantages together using Eq.~\ref{eq:grpo-advantage}, so they share the same reward baseline. However, they were sampled under different conditions. We train on both kinds of trajectories with mixed-policy optimization, following LUFFY~\citep{yan2025luffy} and LTE~\citep{tang2025lte}.

\paragraph{Unguided attempts.}
For an unguided trajectory, let $\rho_{i,t}=\pi_\theta(o_{i,t}\mid H_{i,t})/\pi_{\theta_{\mathrm{old}}}(o_{i,t}\mid H_{i,t})$ be the probability ratio. Both probabilities use the full history (Section~\ref{sec:background}), including tool observations. We bound the log ratio before exponentiating, $\bar\rho_{i,t}=\exp(\operatorname{clip}(\log\rho_{i,t},-20,20))$, and apply

\begin{equation}
\begin{aligned}
C_{i,t}&=\min\!\left(\bar\rho_{i,t}A_i,\operatorname{clip}(\bar\rho_{i,t},1-\epsilon_{\mathrm{lo}},1+\epsilon_{\mathrm{hi}})A_i\right),\\
\mathcal{L}_{\mathrm{GRPO},i,t}&=
\begin{cases}
-C_{i,t}, & A_i\ge0,\\
-\max(C_{i,t},cA_i), & A_i<0.
\end{cases}
\end{aligned}
\label{eq:grpo-loss}
\end{equation}

Here $\epsilon_{\mathrm{lo}}$ and $\epsilon_{\mathrm{hi}}$ control clipping, and the dual-clip bound $c=3$ limits negative-advantage updates.

\paragraph{Removing the insight.}
Since the policy receives no insight at evaluation, we remove the inserted insight before computing the training loss for a guided retry. After stripping, the assistant text and the observations stay in the trajectory, and we score the same actions with the usual history $H_{i,t}$. We write $\widehat H_{i,t}$ for the history that training actually uses, with or without the insight. After stripping, a check searches this history for remaining copies of the insight and logs them (Appendix~\ref{app:prompt-hintgen}).

\paragraph{Guided retries.}
Removing an insight changes the inputs used to calculate a token's probability, but not how that token was sampled. We cannot treat the retry as if it had been generated without guidance. We therefore follow the mixed-policy approach of LTE~\citep{tang2025lte} and use its shaping loss.
\begin{equation}
\begin{aligned}
p_{i,t}&=\pi_\theta(o_{i,t}\mid\widehat H_{i,t}),\qquad
\bar p_{i,t}=\exp\!\left(\operatorname{clip}(\log p_{i,t},-20,20)\right),\\
\mathcal{L}_{\mathrm{guide},i,t}&=-A_i\,\frac{\bar p_{i,t}}{\bar p_{i,t}+\beta},\qquad \beta>0.
\end{aligned}
\label{eq:shaping}
\end{equation}
Like LUFFY and LTE, this loss sets the probability of the sampling policy to one, so it uses the token probability directly instead of an importance ratio. The true sampling probability was computed with the insight in the context, so a ratio against it would compare two different inputs and could take extreme values. Without a ratio near one, PPO clipping would also be one-sided: it would remove the gradient of negative-advantage tokens whose probability is below $1-\epsilon_{\mathrm{lo}}$, which is why LUFFY omits it. The shaping term instead keeps each token's weight below one and shifts the gradient toward tokens that are unlikely without the insight. These are the actions that only the insight made possible, so the update focuses on the behavior the policy still has to learn. The clip on $\log p_{i,t}$ prevents numerical underflow. A token whose log-probability falls below this range gets zero gradient, so the update does not push up tokens that the policy essentially cannot produce without the insight, for example text that only the insight could have supplied.

\paragraph{Combining the losses.}
Let $z_i=1$ if trajectory $i$ uses the guided loss after stripping and any fallback, and $z_i=0$ otherwise. The mask $m_{i,t}$ selects assistant tokens, including replayed text and new reasoning, but not observations, prompt text, or explicit insight tokens. A separate mask may exclude a trajectory that ended abnormally. We count the selected tokens as $N_{\mathrm{on}}=\sum_{i,t}(1-z_i)m_{i,t}$ and $N_{\mathrm{guide}}=\sum_{i,t}z_im_{i,t}$, then minimize

\begin{equation}
\mathcal{L}(\theta)\;=\;
\frac{\sum_{i,t}(1-z_i)m_{i,t}\mathcal{L}_{\mathrm{GRPO},i,t}}{\max(1,N_{\mathrm{on}})}
\;+\;
\frac{\sum_{i,t}z_im_{i,t}\mathcal{L}_{\mathrm{guide},i,t}}{\max(1,N_{\mathrm{guide}})}.
\label{eq:mixed}
\end{equation}

Each denominator counts the selected tokens in the whole collected batch and stays the same for every optimizer minibatch. If a loss has no selected tokens, it contributes zero. A retry whose insight cannot be found keeps it and uses Eq.~\ref{eq:grpo-loss} with $\widehat H_{i,t}$. Because such a retry was sampled with guidance, this loss is only an approximation for it. In the reported runs, this case occurs for at most $0.54\%$ of guided retries (Appendix~\ref{sec:app-qualitative}, Table~\ref{tab:app-strip-rates}). Eq.~\ref{eq:mixed} does not show the reference-KL regularization term. Its mask covers the trajectories of both losses. We use a KL coefficient of $10^{-3}$ at $9$B and zero at $4$B. Appendix~\ref{sec:app-proof} gives sufficient conditions for guidance to raise the chance of sampling a success.

\label{sec:method-algo}
\begin{algorithm}[htbp]
\small
\caption{One training cycle of \method{}.}
\label{alg:pathgrpo}
\begin{algorithmic}[1]
\Require policy $\pi_\theta$, task batch $\mathcal B$, trajectory budget $K$ (even), teacher $\mathcal T$, placement $\ell$
\Ensure updated policy parameters $\theta$
\State $\theta_{\mathrm{old}}\gets\theta$
\For{task $x\in\mathcal B$}
  \State Sample and verify $K/2$ trajectories $G(x)$ without insights
  \If{all trajectories in $G(x)$ fail}
    \State Generate guidance from the failed attempts (Section~\ref{sec:method-insight})
    \State Generate $K/2$ retries using placement $\ell$; if a teacher call gives no usable guidance, sample that retry without an insight
  \Else
    \State Generate $K/2$ further trajectories without insights
  \EndIf
  \State Verify the new trajectories and add them to $G(x)$ to form $G^+(x)$
\EndFor
\State Strip the insight from each guided retry; if the insight cannot be found, use the clipped loss
\State Recompute token probabilities and advantages over each $G^+(x)$
\State Count training tokens for each loss and update $\theta$ with Eq.~\ref{eq:mixed}
\end{algorithmic}
\end{algorithm}

\vspace{-1mm}
\section{Experiments}
\label{sec:experiments}
\vspace{-1mm}

We first test whether training with insights improves the policy when it receives no help at evaluation. We then compare placements and update inputs to understand which choices support that improvement.
Our primary metrics are AppWorld Test-Challenge SGC and TravelPlanner final success. Table~\ref{tab:main} reports the held-out test splits of both domains and TravelPlanner validation. TravelPlanner ablations use the validation split, because the leaderboard limits test submissions.

\vspace{-1mm}
\subsection{Setup}
\label{sec:setup}
\vspace{-1mm}
\paragraph{Models and teachers.}
We train Qwen3-4B-Instruct-2507 and Qwen3.5-9B. Claude Sonnet 4.6 supplies the insights, and we replace it with Claude Haiku 4.5 in the smaller-teacher ablation study. We call the teachers only for the dead groups. We send them only public benchmark material: the task, the failed interaction, and the verifier feedback, plus the reference solution when the teacher writes the insight. For TravelPlanner, we also send the benchmark's candidate pool.

\paragraph{Task pools and splits.}
AppWorld~\citep{trivedi2024appworld} requires the agent to write Python against $9$ apps and $457$ APIs. We use $90$ training tasks from $30$ scenarios and $57$ development tasks. Test-Normal contains $168$ tasks from $56$ scenarios. Test-Challenge contains $417$ tasks from $139$ scenarios. Test-Challenge introduces unseen apps and uses up to six apps per task, rather than the three seen during training. We report task goal completion (TGC), which requires all tests for a task to pass, and scenario goal completion (SGC), which requires every task variant in the scenario to pass. TravelPlanner~\citep{xie2024travelplanner} instead asks the agent to construct a plan satisfying commonsense and hard constraints. We use its $45$ training queries, $180$ validation queries, and $1{,}000$ held-out test queries. We use the validation split for checkpoint selection and ablations. The official leaderboard scores our test submissions.

\paragraph{Evaluation.}
During evaluation, every policy receives the task and interacts with the tools without a teacher or insights. On AppWorld and on TravelPlanner validation, we sample four attempts per task and report pass@$4$ (Appendix~\ref{sec:app-protocol}). Under the standard empirical pass@$4$, \method{} still has the highest AppWorld Test-Challenge SGC at both scales (Table~\ref{tab:app-std-passk}). On TravelPlanner validation, we also report three fractions: delivery, commonsense constraints, and hard constraints. Delivery checks that a plan is returned. Commonsense constraints are implicit rules of a valid trip, such as a reasonable route and no repeated restaurants. Hard constraints are the user's explicit needs, such as budget and room type (Appendix~\ref{sec:app-protocol}). Final success requires all constraints to be satisfied.

For TravelPlanner test, we submit one plan per query and report the leaderboard's final pass rate as pass@$1$. The leaderboard returns aggregate rates and grouped constraint summaries, but not the outcome of each query, which pass@$4$ needs. Our test submissions use the same checkpoints, selected on development data, and the same decoding settings as the validation rows. Appendix~\ref{sec:app-protocol} gives the scoring details.

\paragraph{Training and selection.}
The $4$B policy is an instruct model, and the $9$B policy is a thinking model. Within each model and domain, all methods share the same optimizer, task pool, verifier, context, decoding settings, and rollout budget (Table~\ref{tab:training-settings} in Appendix~\ref{sec:app-protocol} lists the RL hyperparameters). We select checkpoints, prompts, and supervised training epochs on development data only: by pass@$4$ task accuracy on AppWorld and by final success on TravelPlanner. 

\paragraph{Baselines.}
We compare against the untrained Base model and GRPO to measure the gain from training and the further gain from insights. We also adapt NuRL and LTE to the same mixed-policy framework. NuRL uses a global teacher insight and keeps it in the training inputs. LTE uses a deterministic summary of the policy's own failed attempts, places it globally, and strips it before the update. It makes no teacher call. These baselines are matched multi-turn adaptations, because both methods were designed for single-turn reasoning; Appendix~\ref{sec:app-protocol} details the LTE adaptation. Compared with \method{}, NuRL changes the placement and the update inputs, and LTE changes the placement and the source of guidance. NuRL and RFT-hinted receive the same privileged information as \method{}: the same teacher, the same reference solutions, and on TravelPlanner the same candidate pool. So when \method{} scores higher than these two baselines, the reason is \textbf{how} and \textbf{where} it uses this information. At $4$B, we also compare with two teacher-free branching methods, Tree-GRPO and AT$^2$PO (Appendix~\ref{sec:app-branching}).

To test whether supervised training is enough, we include three supervised baselines. SFT trains on reference solutions. Rejection-sampling fine-tuning (RFT) trains on accepted trajectories from the base model. RFT-hinted trains on accepted guided trajectories after stripping. We also start GRPO from each supervised model. To collect accepted trajectories, we repeatedly sample groups of $16$ attempts, remove duplicates, and cap the number of trajectories per task. On AppWorld, the reference programs use helper functions and data that the agent cannot access. We convert them into SFT examples with synthetic environment observations (details and dataset sizes in Appendix~\ref{sec:app-sft-family}).

\vspace{-1mm}
\subsection{Main Results}
\label{sec:main-results}
\vspace{-1mm}
Table~\ref{tab:main} evaluates one guidance configuration of \method{} across both domains and scales. It uses turn-level placement and a selector that reads the failed trajectory and verifier feedback. Only the writer receives the reference solution, and we ask it to derive a procedure from it. Table~\ref{tab:placement} also ablates a reference-free writer.

\begin{table}[t]
\centering
\setlength{\belowcaptionskip}{4pt}
\caption{Results without teacher guidance (\%). TravelPlanner test uses leaderboard pass@$1$; the other columns use pass@$4$. TGC and SGC mean Task and Scenario Goal Completion. TravelPlanner reports delivery, commonsense and hard-constraint fractions, and final success. Bold and underline mark best and second-best per model; $\Delta$ compares with the best other arm. Dashes denote insufficient RFT data. 
}
\label{tab:main}
\small
\setlength{\tabcolsep}{3.4pt}
\begin{tabular}{lccccccccccc}
\toprule
 & & \multicolumn{4}{c}{AppWorld (pass@$4$)} & & \multicolumn{5}{c}{TravelPlanner} \\
\cmidrule(lr){3-6}\cmidrule(lr){8-12}
 & & \multicolumn{2}{c}{Test-Normal} & \multicolumn{2}{c}{Test-Challenge} & & \multicolumn{4}{c}{Validation (pass@$4$)} & \multicolumn{1}{c}{\shortstack{Test\\pass@$1$}} \\
\cmidrule(lr){3-4}\cmidrule(lr){5-6}\cmidrule(lr){8-11}\cmidrule(lr){12-12}
Method & & TGC & SGC & TGC & SGC & & Deliv. & Comm. & Hard & Final & Final \\
\midrule
\blockrow \multicolumn{12}{l}{\emph{Qwen3-4B-Instruct-2507}} \\
Base & & $21.2$ & $7.7$ & $10.4$ & $2.6$ & & $97.4$ & $54.0$ & $13.8$ & $0.0$ & $0.4$ \\
GRPO & & $69.3$ & $53.6$ & $46.5$ & $31.2$ & & $\mathbf{100.0}$ & $94.7$ & $69.1$ & $34.2$ & $27.1$ \\
SFT           & & $0.0$ & $0.0$ & $0.1$ & $0.0$ & & $\mathbf{100.0}$ & $86.9$ & $15.8$ & $5.9$ & $3.6$ \\
SFT $+$ GRPO   & & $0.0$ & $0.0$ & $0.1$ & $0.0$ & & $\mathbf{100.0}$ & $86.8$ & $17.7$ & $9.0$ & $5.0$ \\
RFT                     & & $33.8$ & $18.2$ & $16.2$ & $7.1$ & & \noarm & \noarm & \noarm & \noarm & \noarm \\
RFT $+$ GRPO            & & $68.0$ & $54.4$ & $41.3$ & $29.7$ & & \noarm & \noarm & \noarm & \noarm & \noarm \\
RFT-hinted              & & $37.8$ & $23.9$ & $21.6$ & $10.7$ & & $93.4$ & $78.4$ & $37.5$ & $11.5$ & $4.1$ \\
RFT-hinted $+$ GRPO     & & $77.6$ & $66.1$ & $54.3$ & $\underline{41.2}$ & & $\underline{99.7}$ & $96.2$ & $66.6$ & $41.6$ & $40.3$ \\
NuRL~\citep{chen2025nurl}   & & $\underline{78.1}$ & $\underline{66.4}$ & $\underline{55.1}$ & $40.2$ & & $\mathbf{100.0}$ & $\mathbf{97.2}$ & $\underline{74.3}$ & $\underline{53.4}$ & $\underline{43.6}$ \\
LTE~\citep{tang2025lte} & & $67.6$ & $54.5$ & $45.3$ & $30.5$ & & $\mathbf{100.0}$ & $95.5$ & $69.2$ & $43.2$ & $36.8$ \\
Tree-GRPO~\citep{ji2025tree} & & $72.8$ & $61.2$ & $45.9$ & $29.5$ & & $98.2$ & $94.1$ & $64.1$ & $45.7$ & $39.8$ \\
AT$^2$PO~\citep{zong2026at2po} & & $75.5$ & $63.2$ & $48.7$ & $35.7$ & & $\mathbf{100.0}$ & $96.7$ & $70.4$ & $47.1$ & $41.0$ \\
\oursrow \method{} (ours) & & $\mathbf{81.4}$ & $\mathbf{69.6}$ & $\mathbf{59.0}$ & $\mathbf{44.4}$ & & $\mathbf{100.0}$ & $\underline{97.0}$ & $\mathbf{84.6}$ & $\mathbf{66.3}$ & $\mathbf{56.2}$ \\
\oursrow {\footnotesize $\Delta$ vs.\ best other} & & \gain{3.3} & \gain{3.2} & \gain{3.9} & \gain{3.2} & & \tie{0.0} & \loss{0.2} & \gain{10.3} & \gain{12.9} & \gain{12.6} \\
\midrule
\blockrow \multicolumn{12}{l}{\emph{Qwen3.5-9B}} \\
Base & & $76.3$ & $61.4$ & $52.1$ & $33.1$ & & $96.8$ & $61.8$ & $7.4$ & $0.4$ & $0.0$ \\
GRPO & & $92.1$ & $88.5$ & $80.1$ & $66.2$ & & $\underline{98.2}$ & $\mathbf{97.9}$ & $\underline{96.3}$ & $\underline{93.9}$ & $\underline{82.5}$ \\
SFT           & & $0.0$ & $0.0$ & $0.3$ & $0.0$ & & $\mathbf{100.0}$ & $88.5$ & $18.5$ & $8.4$ & $5.0$ \\
SFT $+$ GRPO   & & $0.0$ & $0.0$ & $0.4$ & $0.0$ & & $\mathbf{100.0}$ & $89.0$ & $21.3$ & $10.0$ & $0.0$ \\
RFT                     & & $83.2$ & $70.3$ & $56.0$ & $39.5$ & & \noarm & \noarm & \noarm & \noarm & \noarm \\
RFT $+$ GRPO            & & $89.1$ & $83.4$ & $70.7$ & $54.0$ & & \noarm & \noarm & \noarm & \noarm & \noarm \\
RFT-hinted              & & $83.5$ & $76.2$ & $66.3$ & $48.8$ & & $78.0$ & $62.1$ & $37.0$ & $9.2$ & $3.1$ \\
RFT-hinted $+$ GRPO     & & $92.2$ & $86.9$ & $77.7$ & $63.2$ & & $78.5$ & $73.1$ & $61.9$ & $39.3$ & $21.0$ \\
NuRL~\citep{chen2025nurl}   & & $92.8$ & $88.9$ & $\underline{83.6}$ & $\underline{73.3}$ & & $93.8$ & $93.1$ & $89.9$ & $86.5$ & $70.9$ \\
LTE~\citep{tang2025lte} & & $\underline{93.1}$ & $\underline{91.1}$ & $80.5$ & $68.7$ & & $97.2$ & $96.8$ & $93.9$ & $89.0$ & $63.6$ \\
\oursrow \method{} (ours) & & $\mathbf{93.8}$ & $\mathbf{91.7}$ & $\mathbf{85.3}$ & $\mathbf{75.4}$ & & $\mathbf{100.0}$ & $\underline{97.1}$ & $\mathbf{96.6}$ & $\mathbf{96.0}$ & $\mathbf{87.0}$ \\
\oursrow {\footnotesize $\Delta$ vs.\ best other} & & \gain{0.7} & \gain{0.6} & \gain{1.7} & \gain{2.1} & & \tie{0.0} & \loss{0.8} & \gain{0.3} & \gain{2.1} & \gain{4.5} \\
\bottomrule
\end{tabular}
\end{table}

\paragraph{The trained policy improves without help at evaluation.}
\method{} improves held-out performance in both domains. At $4$B, AppWorld Test-Challenge SGC rises from $31.2$ with GRPO to $44.4$ with \method{}, a gain of $13.2$ points. At $9$B, it rises from $66.2$ to $75.4$, a gain of $9.2$ points. TravelPlanner test pass@$1$ rises from $27.1$ to $56.2$ at $4$B and from $82.5$ to $87.0$ at $9$B, gains of $29.1$ and $4.5$ points. TravelPlanner validation final success at pass@$4$ also improves over GRPO, by $32.1$ points at $4$B and $2.1$ at $9$B. Validation and test scores use different splits and numbers of attempts. Appendix~\ref{sec:app-published} compares with state-of-the-art AppWorld results~\citep{chen2025loop}.

\paragraph{Single-turn guidance methods do not transfer reliably.}
NuRL is competitive on AppWorld, where its Test-Challenge SGC reaches $40.2$ at $4$B and $73.3$ at $9$B, against $44.4$ and $75.4$ for \method{}. On TravelPlanner test, NuRL and LTE reach $43.6$ and $36.8$ at $4$B, above GRPO's $27.1$. At $9$B, they reach $70.9$ and $63.6$, below GRPO's $82.5$. These mixed results motivate the comparisons in Section~\ref{sec:placement-results}. At $9$B, the base model already solves more tasks: only $27.8\%$ of AppWorld groups are dead at the first step, compared with $77.8\%$ at $4$B, and the teacher is called on only $3\%$ of AppWorld training steps (Appendix~\ref{sec:app-cost}). Fewer dead groups leave less room for guidance, which fits the smaller lead over the other guidance methods at $9$B. \method{} still scores above GRPO, and its lead over the best other method on AppWorld is $0.6$ to $2.1$ points.

\paragraph{The supervised baselines remain below \method{}.}
With so few tasks, supervised warm starts have little data. TravelPlanner's base policy yields only one accepted trajectory in $2{,}880$ collection attempts at each scale, too little for plain RFT. Training directly on reference solutions (SFT) stays far below RL in both domains. On AppWorld, the reference programs call helpers and data that the agent cannot access (Appendix~\ref{sec:app-sft-family}), so these rows show only what the policy learns from imitating these programs. The RFT rows test demonstrations that the agent can execute: they train only on executed trajectories that the verifier accepted. These rows also stay below \method{}: at $4$B, RFT and RFT-hinted reach $7.1$ and $10.7$ AppWorld Test-Challenge SGC. On TravelPlanner, the SFT data uses real tool outputs, and SFT still reaches only $5.9$ validation final success. RFT $+$ GRPO also stays below GRPO on AppWorld Test-Challenge SGC at both scales ($29.7$ versus $31.2$, and $54.0$ versus $66.2$). \method{} uses the same references differently: its writer turns them into procedural insights, and \method{} has the highest score in every test column of Table~\ref{tab:main}. Adding GRPO after RFT-hinted helps at $4$B: RFT-hinted $+$ GRPO reaches $41.2$ AppWorld Test-Challenge SGC, between GRPO and \method{}. At $9$B, it reaches $63.2$, below both GRPO and \method{}. On TravelPlanner test at $4$B, it reaches $40.3$, between GRPO and \method{}. Appendix~\ref{sec:app-sft-family} gives dataset sizes, collection budgets, and the reference SFT construction.

\vspace{-1mm}
\subsection{Which Design Choices Matter?}
\label{sec:placement-results}
\vspace{-1mm}
\begin{wraptable}{R}{0.55\textwidth}
\vspace{-6mm}
\centering
\setlength{\belowcaptionskip}{4pt}
\caption{Placement, update, and teacher choices at $4$B (pass@$4$, \%). AppWorld shows Test-Challenge SGC, and TravelPlanner shows validation final success. The Global (NuRL variant) row repeats NuRL from Table~\ref{tab:main}. Bold marks the best value.}
\label{tab:placement}
\small
\setlength{\tabcolsep}{3pt}
\begin{tabular}{lcc}
\toprule
Setting & AppWorld & TravelPlanner \\
\midrule
GRPO & $31.2$ & $34.2$ \\
\oursrow \method{} & $\mathbf{44.4}$ & $\mathbf{66.3}$ \\
\midrule
\multicolumn{3}{l}{\emph{Placement (with stripping)}} \\
\quad Global & $13.5$ & $0.9$ \\
\quad Stacked & $23.3$ & $63.3$ \\
\multicolumn{3}{l}{\emph{Restart turn}} \\
\quad Random turn & $43.1$ & $0.4$ \\
\quad Midpoint turn & $42.9$ & $53.6$ \\
\multicolumn{3}{l}{\emph{Insight kept in the update}} \\
\quad Global (NuRL variant) & $40.2$ & $53.4$ \\
\quad Turn-level, kept & $41.7$ & $36.4$ \\
\multicolumn{3}{l}{\emph{Reference solution}} \\
\quad Reference-free writer & $41.9$ & $56.1$ \\
\quad Reference-informed selector & $35.6$ & $61.7$ \\
\multicolumn{3}{l}{\emph{Teacher size}} \\
\quad Haiku teacher & $41.7$ & $64.8$ \\
\bottomrule
\end{tabular}
\vspace{-2mm}
\end{wraptable}

The main results do not show where the insight should enter, whether it should stay in the update, or what the teacher should read. Table~\ref{tab:placement} compares these choices at $4$B, and Appendix~\ref{sec:app-ablations} gives all metrics. The placement runs share the teacher, verifier, and rollout budget, and the writer always reads the reference solution. The placement also changes what the writer diagnoses, so each comparison tests a placement together with the insight written for it. To separate the two, we replay $200$ AppWorld dead groups and keep the insight text fixed (Appendix~\ref{sec:app-qualitative}, Table~\ref{tab:app-replay}). The same teacher insight rescues $27.5\%$ of the groups when it enters at the teacher-chosen turn, and $8.0\%$ when it enters in the system prompt (global). A restart from the chosen turn without an insight rescues $4.5\%$. So on AppWorld, the position matters even when the content stays the same.

\paragraph{Turn-level placement scores highest.}
With stripping in every run, turn-level placement scores above global and stacked placement in both domains. It also scores above the Global (NuRL variant) row, which keeps a global insight in the update. On TravelPlanner, the Global run never improved and then fell to zero, and restarts with different seeds failed in the same way. This comparison therefore also reflects training stability (Appendix~\ref{sec:app-placement-full}, Table~\ref{tab:app-placement-full}).

\paragraph{A teacher-chosen restart turn scores highest.}
Within turn-level placement, the teacher-chosen turn scores above a random turn and the midpoint turn. The advantage is large on TravelPlanner ($12.7$ points over the midpoint turn) and small on AppWorld ($1.3$ and $1.5$ points). On TravelPlanner, the Random turn run fell to zero across restarts with different seeds (Appendix~\ref{sec:app-placement-full}, Table~\ref{tab:app-placement-full}). A random turn can come after the choice that caused the failure, so the replayed prefix keeps that error. This run rescues only $2.4\%$ of dead groups, against $13.8\%$ for \method{} (Appendix~\ref{sec:app-qualitative}, Table~\ref{tab:app-mechanism}). On AppWorld, the teacher-chosen turn rescues more dead groups than a random or midpoint turn ($53.3\%$ against $47.4\%$ and $47.3\%$). The final gap is smaller for two reasons. First, few groups need help: about $20\%$ are dead at this stage of training, against $55\%$ to $100\%$ on TravelPlanner. Second, we hypothesize that AppWorld errors are easier to recover from: after a restart, the agent can query the apps again. In TravelPlanner, an early wrong city or transport choice fixes the rest of the plan.

\paragraph{Stripping helps turn-level retries but not global ones.}
With turn-level placement, stripping scores higher than keeping the insight in both domains. With global placement, stripping lowers the scores, from $40.2$ to $13.5$ on AppWorld and from $53.4$ to $0.9$ on TravelPlanner. We hypothesize that a global insight shapes the whole retry, so after stripping, every token of the retry is trained without the insight that produced it. A turn-level insight shapes only the turns after the restart turn, which the teacher places $71\%$ and $61\%$ of the way through the trajectory on average (Appendix~\ref{sec:app-placement-full}).

\paragraph{The reference solution helps the writer but not the selector.}
The reference-informed writer scores higher than the reference-free writer, by $2.5$ points on AppWorld and $10.2$ points on TravelPlanner. The selector shows the opposite effect. The Reference-informed selector, which also reads the reference solution, scores $8.8$ and $4.6$ points lower. We hypothesize that this selector compares the failed trajectory with the reference solution and picks the turn where they diverge. In a multi-turn task, however, the agent can reach the correct result along many paths, so the first divergence from the reference need not be the turn that caused the failure. \method{} therefore does not give the reference solution to the selector. It gives the reference solution only to the writer, which uses it as extra context to explain how to find the correct result from the chosen turn. Both comparisons also change the prompt instructions (Appendix~\ref{sec:app-placement}, Tables~\ref{tab:app-kground} and~\ref{tab:app-prompt}).

\paragraph{A smaller teacher keeps most of the gain.}
With the Haiku teacher, \method{} trails the Sonnet run by $2.7$ and $1.5$ points. It still keeps $10.5$ of the $13.2$-point AppWorld gain over GRPO and $30.6$ of the $32.1$-point TravelPlanner gain (Appendix~\ref{sec:app-teacher}, Table~\ref{tab:app-teacher}). The gain also holds with four open-weight teachers. Every teacher in Table~\ref{tab:app-teacher} scores at least $7.3$ points above GRPO on AppWorld and $20.8$ points on TravelPlanner. The small gpt-oss-20b reaches $45.6$ on AppWorld, close to Sonnet.

\paragraph{Rescue rates do not explain the placement gap.}
On AppWorld, global and turn-level insights rescue $52.6\%$ and $53.3\%$ of guided groups, yet the Global run scores $30.9$ points lower. This fits the hypothesis above: after stripping, the policy trains on global rescues that depended on the insight throughout (Appendix~\ref{sec:app-qualitative}, Table~\ref{tab:app-mechanism}). Retries without new information rescue far fewer groups. At $4$B, eight extra unguided attempts rescue $13.9\%$ of dead groups on AppWorld and $0.3\%$ on TravelPlanner, LTE's retries $10.7\%$ and $0.7\%$, and \method{}'s guided retries $53.3\%$ and $13.8\%$ (Table~\ref{tab:app-unguided}).

\paragraph{Teacher cost.}
These improvements require extra teacher work even though the rollout budget is fixed. Across the two model scales, teacher tokens equal $0.2\%$ to $7.0\%$ of the policy's tokens on AppWorld and $28.9\%$ to $35.0\%$ on TravelPlanner. 
In wall-clock time, teacher calls and guided retries add $0.7\%$ to $33.3\%$ to the training-step time. At equal wall-clock time, \method{} still has the higher development score in all four settings (Appendix~\ref{sec:app-cost}, Table~\ref{tab:app-overhead}). Appendix~\ref{sec:app-cost} gives the accounting, including repeated API requests, and Appendix~\ref{sec:app-learning-curves} shows the training curves.

\vspace{-1mm}
\section{Related Work}
\label{sec:related}
\vspace{-1mm}

\paragraph{Hints for failed attempts.}
Several methods help the policy produce better attempts after failure. NuRL~\citep{chen2025nurl} supplies abstract hints derived from the final answer, including teacher-generated hints, and LTE~\citep{tang2025lte} lists the policy's own wrong answers as a hint. GOLF~\citep{huang2026golf} combines external critiques with the group's attempts to write refined attempts, and adds them to training as off-policy examples. Two recent methods also target dead groups. DAPO~\citep{yu2025dapo} drops these groups and samples other tasks. In our $4$B AppWorld run, this would drop $77.8\%$ of the groups at the first training step (Figure~\ref{fig:teaser}). HDPO~\citep{ding2026hdpo} works on single-turn math. It gives the policy ground-truth information, keeps the policy's correct solutions, and distills these solutions back into the policy. 
We study how to adapt these approaches to multi-turn agents: where an insight should enter and how it should be written.

\paragraph{Guidance in multi-turn agents.}
Earlier agent methods already use guidance and chosen restart turns. Agent-RLVR~\citep{da2025agentrlvr} collects guided software-engineering trajectories, and ActGuide-RL~\citep{ji2026actguide} adds action guidance to the task prompt and adapts how much it gives to the task difficulty. ToolAnchor~\citep{liu2026toolanchor} studies intervention rounds and trains replacement actions before GRPO. Fission-GRPO~\citep{zhang2026fissiongrpo} generates recovery attempts from diagnostic feedback. R$^3$L~\citep{shi2026r3l} and PivoARL~\citep{guo2026pivoarl} select turns for self-guided retries. 
Unlike these self-guided retries, our insights come from a teacher that reads the reference solution, and we test where such guidance should enter and whether it should stay in the inputs to the update. ToolAnchor differs in two more ways: its teacher does not see the ground-truth answer, and it builds supervised data offline. We instead guide retries inside RL and strip the guidance. Our replay also tests self-guided retries: an insight that the policy writes itself rescues $11.6\%$ of AppWorld dead groups, against $27.5\%$ for the teacher's insight (Table~\ref{tab:app-replay}).

\paragraph{Branching, rollout allocation, and process rewards.}
Other methods change how the rollout budget is used. Tree-GRPO~\citep{ji2025tree}, BPO~\citep{he2026branching}, TRACE~\citep{zou2026trace}, and AT$^2$PO~\citep{zong2026at2po} branch from the policy's own intermediate states. VinePPO~\citep{kazemnejad2024vineppo} rolls out from intermediate reasoning steps to estimate values, and AR3PO~\citep{zhang2025improving} reuses a past correct response and gives harder prompts more attempts. These methods improve credit assignment or the use of the rollout budget. Their learning signal still comes from the rewards of the policy's own samples. StepSearch~\citep{zheng2025stepsearch} and IGPO~\citep{wang2025information} make the reward denser: StepSearch adds step-level signals computed from gold documents, and IGPO adds turn-level signals computed from the ground-truth answer. Like \method{}, they use gold supervision, but they turn it into a reward for the policy's own steps. \method{} instead turns it into an insight that changes the retry, so a group in which every attempt fails gains real successes that the verifier rewards. The two uses are complementary (Appendix~\ref{sec:app-related}).

\paragraph{Learning from privileged information.}
Guided retries change what the policy generates. Other methods instead give richer feedback on trajectories it has already produced. EviBack~\citep{ma2026eviback} adds teacher supervision to dead groups, and SDAR~\citep{lu2026sdar} adds token-level signals from a teacher that sees retrieved skills. Removing hints before learning is an older idea: STaR~\citep{zelikman2022star} writes a rationale while it sees the answer, then trains on that rationale without the answer. Prefix-RFT~\citep{huang2025prefixrft} studies a different choice: its demonstration prefix stays in the input, and the question is whether those tokens also count in the loss. Our comparison of keeping and stripping the insight changes the input itself. Appendix~\ref{sec:app-related} covers more methods.

\vspace{-1mm}
\section{Discussion and Limitations}
\label{sec:discussion}
\vspace{-1mm}

\paragraph{How to use a reference solution in a multi-turn agent.}
Our ablations suggest a simple recipe for turning a reference solution into a learning signal. First, the teacher locates the failing turn without the reference solution. Second, the teacher reads the reference solution and explains how to reach the correct result from that turn. Third, the insight enters the retry at that turn and is removed before the update. On both primary metrics, each of these choices scores higher than its alternative in Table~\ref{tab:placement}. The choices also depend on each other. Stripping helps a turn-level insight but lowers the scores of a global one. The same insight text also rescues fewer dead groups in the prompt than at the chosen turn. Neither result follows from single-turn hint methods, where the hint can only enter the prompt. Our contribution is therefore to show how to use insights in multi-turn agents: where the insight should enter, whether it should be stripped, and what the teacher should see.

\paragraph{General capability.}
Training with insights changes general capability less than GRPO does. On $5$ benchmarks, the \method{} policy changes the mean score from its base model by $-0.3$ points at $4$B and $+1.2$ points at $9$B, while GRPO changes it by $-1.6$ and $-2.1$ points (Appendix~\ref{sec:app-regression}). 

\paragraph{Limitations.}
\method{} needs a verifier and a reference solution for each training task, and it calls an external teacher. These needs match the data-scarce setting we target: both benchmarks provide a reference solution for each of their few training tasks, and the teacher is called only on dead groups. The same needs also limit where the method applies. A domain without reference solutions needs another source of guidance, and we test only two benchmarks. The teacher also costs training time: guidance adds up to $33.3\%$ to the training-step time on TravelPlanner (Table~\ref{tab:app-overhead}). With the smaller Haiku teacher, \method{} keeps most of its gain (Section~\ref{sec:placement-results}). Finally, each training run takes about $48$ hours on eight H200 GPUs, so we report one run per setting. 

\vspace{-1mm}
\section{Conclusion}
\label{sec:conclusion}
\vspace{-1mm}
When training data is scarce, many GRPO groups of a multi-turn agent contain only failed attempts and give no learning signal. We introduced \method{}, which turns these dead groups into a learning signal. A frozen teacher picks the turn where the agent went wrong, then reads the reference solution and writes an insight. The policy retries from that turn with the insight, and the insight is removed before the update. With one guidance configuration, only $90$ AppWorld and $45$ TravelPlanner training tasks, and no supervised stage, \method{} outperforms GRPO, supervised warm starts followed by GRPO, and our adaptations of NuRL and LTE on both benchmarks' held-out tests at both scales. Our extensive ablations show that in a multi-turn agent, where the insight enters and whether it stays in the update strongly affect how much the policy learns. More broadly, our results suggest that a few reference solutions, too few to help as supervised data, can still guide RL when a teacher turns them into turn-level insights. Since it needs only a verifier, a teacher model, and one reference solution per training task, we expect it to apply to other multi-turn tasks with little training data.

\clearpage
\endgroup
\section*{AI Use Statement}

A generative model is a component of the proposed method. \method{} queries a frozen teacher LLM (Claude Sonnet 4.6; the teacher ablation instead uses Claude Haiku 4.5, GLM-4.7-Flash, gpt-oss-20b, gpt-oss-120b, or Qwen3-Next-80B) to choose restart turns and to write the insights that guide retries of dead groups. The insights guide the sampled retries and are removed before the update. The RFT-hinted baseline also trains on retries guided by these insights. The teacher is never fine-tuned, adapted, or distilled, and it is queried only on dead groups. \hyperref[sec:experiments]{Section~\ref*{sec:experiments}}, \hyperref[sec:app-cost]{Appendix~\ref*{sec:app-cost}}, and \hyperref[sec:app-protocol]{Appendix~\ref*{sec:app-protocol}} give the models, decoding settings, and teacher calls. \hyperref[sec:method-loss]{Section~\ref*{sec:method-loss}} describes how we remove the insight and check for remaining copies.

Beyond this role in the method, we used generative AI tools for the following tasks with required disclosure: giving feedback on whether the paper's claims match its tables and figures, and polishing the wording and notation of the analysis without changing its argument. We have not used generative AI tools for designing the method, implementing it, running or analyzing the experiments, or formulating the mathematical claims. Additionally, we used generative AI tools for tasks with recommended disclosure: writing boilerplate code, drafting and editing parts of the paper for readability, and searching for and checking related work. We reviewed every AI-assisted contribution, and we take full responsibility for the final content of this work, including its text, claims, and artifacts.

\section*{Ethics Statement}

Both benchmarks are public and run in simulated environments. AppWorld simulates a digital society, and TravelPlanner checks plans with a deterministic checker. No human subjects, personal data, customer data, or proprietary data are used anywhere in training or evaluation, and we release no new data. The teacher LLM is accessed as a hosted inference endpoint, and we send no benchmark content to that endpoint beyond the prompts described in Appendix~\ref{app:prompts}.

\section*{Reproducibility Statement}

We implement \method{} on the verl reinforcement-learning framework~\citep{sheng2024hybridflow} and use vLLM~\citep{kwon2023vllm} to run evaluation. Each training run uses $8$ H200 GPUs for about $48$ hours. \hyperref[sec:method]{Section~\ref*{sec:method}} and \hyperref[alg:pathgrpo]{Algorithm~\ref*{alg:pathgrpo}} specify the full training cycle: how we collect trajectories, when we call the teacher, how we place and strip insights, and the losses in \hyperref[eq:grpo-advantage]{Eqs.~\ref*{eq:grpo-advantage}} to~\hyperref[eq:mixed]{\ref*{eq:mixed}}. \hyperref[sec:experiments]{Section~\ref*{sec:experiments}} names the models, teachers, and baselines. \hyperref[sec:app-protocol]{Appendix~\ref*{sec:app-protocol}} lists the training and evaluation settings (\hyperref[tab:training-settings]{Table~\ref*{tab:training-settings}}), the bootstrap estimator, the TravelPlanner scoring rules and leaderboard submission, and our LTE adaptation. \hyperref[app:prompts]{Appendix~\ref*{app:prompts}} gives the teacher prompts, abridged where marked, the rules that map the selector's output to a restart turn, and how we check for copies of the insight after stripping. \hyperref[sec:app-sft-family]{Appendix~\ref*{sec:app-sft-family}} describes how we build the supervised baselines, and \hyperref[sec:app-cost]{Appendix~\ref*{sec:app-cost}} reports the teacher calls and tokens. \hyperref[sec:app-proof]{Appendix~\ref*{sec:app-proof}} analyzes when guidance raises the chance of sampling a success.

\bibliographystyle{iclr2027_conference}
\bibliography{references}

\appendix
\clearpage
\section*{Appendix}
\setlength{\belowcaptionskip}{4pt}

\section{Comparison with Published AppWorld Results}
\label{sec:app-published}
Table~\ref{tab:app-published} compares \method{} with fourteen systems from \citet{chen2025loop}: four prompted models, two preference-optimization methods, and eight reinforcement-learning methods, including four LOOP variants. Here we report our method at pass@$1$ to match the single attempt of the published results.

\begin{table}[h]
\centering
\caption{AppWorld single-attempt results (\%). Rows above \emph{Ours} are quoted from \citet{chen2025loop}. TGC = Task Goal Completion; SGC = Scenario Goal Completion. Bold marks the best value, and underlining marks the second best.}
\label{tab:app-published}
\small
\setlength{\tabcolsep}{5pt}
\begin{tabular}{lccccc}
\toprule
 & & \multicolumn{2}{c}{Test-Normal} & \multicolumn{2}{c}{Test-Challenge} \\
\cmidrule(lr){3-4}\cmidrule(lr){5-6}
System & Params & TGC & SGC & TGC & SGC \\
\midrule
\blockrow \multicolumn{6}{l}{\emph{Prompted, no fine-tuning}} \\
GPT-4o                     & ---   & $48.8$ & $32.1$ & $30.2$ & $13.0$ \\
OpenAI o1                  & ---   & $61.9$ & $41.1$ & $36.7$ & $19.4$ \\
Llama 3 70B                & $70$B & $24.4$ & $17.9$ & $7.0$  & $4.3$  \\
Qwen2.5-32B-Instruct       & $32$B & $39.2$ & $18.6$ & $21.0$ & $7.5$  \\
\addlinespace[1.5pt]
\blockrow \multicolumn{6}{l}{\emph{Preference optimization}} \\
DPO-MCTS                   & $32$B & $57.0$ & $31.8$ & $31.8$ & $13.7$ \\
DMPO                       & $32$B & $59.0$ & $36.6$ & $36.3$ & $18.4$ \\
\addlinespace[1.5pt]
\blockrow \multicolumn{6}{l}{\emph{Reinforcement learning}} \\
PPO (learned critic)       & $32$B & $50.8$ & $28.9$ & $26.4$ & $10.5$ \\
RLOO                       & $32$B & $57.2$ & $35.7$ & $36.7$ & $17.4$ \\
GRPO                       & $32$B & $58.0$ & $36.8$ & $39.5$ & $22.4$ \\
GRPO, no KL                & $32$B & $59.0$ & $35.7$ & $42.7$ & $21.3$ \\
LOOP (bandit)              & $32$B & $53.3$ & $33.6$ & $27.7$ & $13.0$ \\
LOOP (turn)                & $32$B & $64.1$ & $43.5$ & $40.8$ & $26.5$ \\
LOOP RwNorm (token)        & $32$B & $61.9$ & $44.1$ & $39.8$ & $20.4$ \\
LOOP (token)               & $32$B & $\underline{71.3}$ & $\underline{53.6}$ & $\underline{45.7}$ & $\underline{26.6}$ \\
\midrule
\blockrow \multicolumn{6}{l}{\emph{Ours}} \\
\oursrow \method{}, Qwen3-4B-Instruct-2507 & $4$B & $63.5$ & $44.3$ & $39.5$ & $20.8$ \\
\oursrow \method{}, Qwen3.5-9B        & $9$B & $\mathbf{85.2}$ & $\mathbf{74.0}$ & $\mathbf{69.8}$ & $\mathbf{50.6}$ \\
\bottomrule
\end{tabular}
\end{table}

At $9$B, \method{} exceeds all fourteen listed systems on all four metrics. It has roughly a quarter of the parameters of the fine-tuned systems. Its margins over LOOP (token), the strongest comparator in this table, are $13.9$ on Test-Normal TGC, $20.4$ on Test-Normal SGC, $24.1$ on Test-Challenge TGC, and $24.0$ on Test-Challenge SGC. The largest margins occur on Test-Challenge, which introduces unseen apps and is the hardest split.

At $4$B, with an eighth of the parameters of the fine-tuned comparators, \method{} exceeds both preference-optimization systems, PPO, RLOO, and LOOP (bandit) on all four metrics. It exceeds LOOP RwNorm on three of the four metrics, and LOOP (turn) only on Test-Normal SGC ($44.3$ versus $43.5$). LOOP (token) is ahead of the $4$B \method{} on all four metrics, by $5.8$ to $9.3$ points.

Against the published $32$B GRPO, the $4$B \method{} gives mixed results. It leads on Test-Normal TGC ($63.5$ versus $58.0$) and SGC ($44.3$ versus $36.8$), ties on Test-Challenge TGC at $39.5$, and trails on Test-Challenge SGC ($20.8$ versus $22.4$). The no-KL GRPO row is also ahead of the $4$B \method{} on both Test-Challenge metrics. The $4$B \method{} also exceeds prompted OpenAI o1, by $1.4$ to $3.2$ points.

\section{Additional Ablation Studies}
\label{sec:app-ablations}
\subsection{Placement, Turn Selection, and Stripping}
\label{sec:app-placement-full}
Table~\ref{tab:app-placement-full} gives all metrics for the placement, turn-selection, and stripping comparisons summarized in Table~\ref{tab:placement}. On average, the teacher places the insight at turn $14.2$ on AppWorld and turn $10.2$ on TravelPlanner, which is $71\%$ and $61\%$ of the way through the trajectory.

With stripping, the development task accuracy of the Global and Stacked runs peaked at $66.1\%$ and $86.0\%$, against $95.4\%$ for \method{}.

On TravelPlanner, the Global and Random turn arms never rose above their early final success ($0.9\%$ and $0.4\%$), and then stayed at zero until the runs ended. Several restarts with different seeds failed in the same way. We hypothesize that both arms fail because the policy never gets a success that it can reproduce without help. On TravelPlanner, every initial group is dead at the first step (Table~\ref{tab:app-cost}), so early positive rewards come only from guided retries. When such retries are rare, or depend on the insight throughout, the update mostly lowers the probability of the policy's own failed attempts. Section~\ref{sec:placement-results} gives two observations that support this. The Global (NuRL variant) arm, which differs from the Global arm only in keeping the insight during the update, reaches $53.4$ final success instead of $0.9$. The Random turn arm rescues only $2.4\%$ of its dead groups, the lowest rate of any TravelPlanner arm (Table~\ref{tab:app-mechanism}).

The ``Turn-level, kept'' arm keeps the insight in the context used to compute the training loss. Otherwise, it uses the same training setup as \method{}. Trained for roughly twice as long, it reaches $41.7$ SGC, still below the $44.4$ of \method{}. These results favor stripping for turn-level guidance, even though the kept arm used more training compute.

\begin{table}[h]
\centering
\caption{Placement, turn selection, and stripping on Qwen3-4B-Instruct-2507 (pass@$4$, \%). Each row changes the factor named in its group heading. Metrics as in Table~\ref{tab:main}. Training-window differences are described in the text.}
\label{tab:app-placement-full}
\small
\setlength{\tabcolsep}{4pt}
\begin{tabular}{lcccccccc}
\toprule
 & \multicolumn{4}{c}{AppWorld} & \multicolumn{4}{c}{TravelPlanner validation} \\
\cmidrule(lr){2-5}\cmidrule(lr){6-9}
 & \multicolumn{2}{c}{Test-Normal} & \multicolumn{2}{c}{Test-Challenge} & & \multicolumn{2}{c}{constraint fraction} & \\
\cmidrule(lr){2-3}\cmidrule(lr){4-5}\cmidrule(lr){7-8}
Arm & TGC & SGC & TGC & SGC & Deliv. & Comm. & Hard & Final \\
\midrule
\oursrow \method{} (ours)  & $81.4$ & $69.6$ & $59.0$ & $44.4$ & $100.0$ & $97.0$ & $84.6$ & $66.3$ \\
\addlinespace[1.5pt]
\multicolumn{9}{l}{\quad\emph{Placement (with stripping)}} \\
\quad\quad Global                  & $47.1$ & $32.3$ & $24.7$ & $13.5$ & $99.1$ & $55.2$ & $12.4$ & $0.9$ \\
\quad\quad Stacked                 & $65.1$ & $51.1$ & $39.4$ & $23.3$ & $99.6$ & $97.5$ & $83.5$ & $63.3$ \\
\addlinespace[1.5pt]
\multicolumn{9}{l}{\quad\emph{Restart turn}} \\
\quad\quad Random turn             & $79.6$ & $67.6$ & $60.9$ & $43.1$ & $97.6$ & $54.5$ & $13.4$ & $0.4$ \\
\quad\quad Midpoint turn           & $79.2$ & $67.0$ & $56.7$ & $42.9$ & $100.0$ & $95.8$ & $71.4$ & $53.6$ \\
\addlinespace[1.5pt]
\multicolumn{9}{l}{\quad\emph{Insight kept in the update}} \\
\quad\quad Turn-level, kept        & $74.1$ & $64.9$ & $57.7$ & $41.7$ & $100.0$ & $93.1$ & $60.8$ & $36.4$ \\
\bottomrule
\end{tabular}
\end{table}

\subsection{What the Teacher May Read}
\label{sec:app-placement}
Because the teacher selects the turn and writes the insight in separate calls, we can vary what each call reads and how it is instructed. We report two ablations on Qwen3-4B-Instruct-2507. Both keep the placement, the teacher model, the rollout budget, and the verifier fixed, and both use the AppWorld test and TravelPlanner validation metrics of Table~\ref{tab:main} at pass@$4$.

\paragraph{What the selector may read.}
Table~\ref{tab:app-kground} compares three selector configurations. The trajectory-only selector reads the failed trajectory. The main selector also reads verifier feedback, while the third selector receives the trajectory, feedback, and reference solution. 
On TravelPlanner, the two selectors that read the feedback also receive the candidate pool. All three use the same reference-informed writer. Because the writer reads the reference solution, an insight can use it even when the selector does not.

Compared with the main selector, the trajectory-only selector loses $1.2$ points of Test-Challenge SGC and $0.6$ points of TravelPlanner final success, but gains $1.6$ points of Test-Challenge TGC. The selector that also reads the reference solution loses $8.8$ points of Test-Challenge SGC and $4.6$ points of TravelPlanner final success, and it is the worst in six of the eight columns. As Section~\ref{sec:placement-results} discusses, a selector that reads the reference solution may pick the turn where the failed trajectory first diverges from it, and in a multi-turn task this need not be the turn that caused the failure.

\begin{table}[h]
\centering
\caption{Selector ablation on Qwen3-4B-Instruct-2507 (pass@$4$, \%). The writer's inputs stay fixed. Metrics as in Table~\ref{tab:main}. Bold marks the best value, and underlining marks the second best.}
\label{tab:app-kground}
\small
\setlength{\tabcolsep}{4pt}
\begin{tabular}{lcccccccc}
\toprule
 & \multicolumn{4}{c}{AppWorld} & \multicolumn{4}{c}{TravelPlanner validation} \\
\cmidrule(lr){2-5}\cmidrule(lr){6-9}
 & \multicolumn{2}{c}{Test-Normal} & \multicolumn{2}{c}{Test-Challenge} & & \multicolumn{2}{c}{constraint fraction} & \\
\cmidrule(lr){2-3}\cmidrule(lr){4-5}\cmidrule(lr){7-8}
Selector's view & TGC & SGC & TGC & SGC & Deliv. & Comm. & Hard & Final \\
\midrule
Trajectory only & $\underline{81.0}$ & $\underline{62.6}$ & $\mathbf{60.6}$ & $\underline{43.2}$ & $\mathbf{100.0}$ & $\underline{97.4}$ & $\underline{83.9}$ & $\underline{65.7}$ \\
\oursrow \method{} (trajectory + feedback) & $\mathbf{81.4}$ & $\mathbf{69.6}$ & $\underline{59.0}$ & $\mathbf{44.4}$ & $\mathbf{100.0}$ & $97.0$ & $\mathbf{84.6}$ & $\mathbf{66.3}$ \\
Trajectory + feedback + reference & $77.8$ & $62.1$ & $52.1$ & $35.6$ & $\mathbf{100.0}$ & $\mathbf{97.8}$ & $81.5$ & $61.7$ \\
\bottomrule
\end{tabular}
\end{table}

\paragraph{What the insight writer may read.}
Table~\ref{tab:app-prompt} compares a reference-free writer with the reference-informed writer used by \method{}. Both writers receive the failed trajectory and verifier feedback, but only the reference-informed writer receives the reference solution. We ask this writer for a selection or procedure rule that lets the agent find the right result from its own observations, without copying names, fields, or values from the solution. 

On Test-Challenge, the policy trained with the reference-informed writer reaches $59.0$ TGC and $44.4$ SGC, compared with $57.8$ and $41.9$ when trained with the reference-free writer. The reference-informed configuration also leads in every TravelPlanner column, and its final success is $10.2$ points higher. On Test-Normal, however, the policy trained with the reference-free writer scores higher: $84.5$ TGC and $75.4$ SGC, compared with $81.4$ and $69.6$ for the reference-informed writer.

The reference-free writer also produces shorter TravelPlanner insights ($55$ versus $452$ tokens). With these shorter insights, the policy rescues a smaller share of dead groups: $3.5\%$, against $13.8\%$ for the reference-informed writer (Appendix~\ref{sec:app-qualitative}). The larger TravelPlanner differences fit the idea that more detailed guidance helps the policy satisfy several constraints at once. We selected the reference-informed writer on development data and use it in both domains and at both scales. The price of this fixed choice is its lower Test-Normal score.

\begin{table}[h]
\centering
\caption{Writer ablation on Qwen3-4B-Instruct-2507 (pass@$4$, \%). Only the reference-informed writer reads the reference solution, and its prompt forbids copying literals from it. Metrics as in Table~\ref{tab:main}. Bold marks the better writer.}
\label{tab:app-prompt}
\small
\setlength{\tabcolsep}{4pt}
\begin{tabular}{lcccccccc}
\toprule
 & \multicolumn{4}{c}{AppWorld} & \multicolumn{4}{c}{TravelPlanner validation} \\
\cmidrule(lr){2-5}\cmidrule(lr){6-9}
 & \multicolumn{2}{c}{Test-Normal} & \multicolumn{2}{c}{Test-Challenge} & & \multicolumn{2}{c}{constraint fraction} & \\
\cmidrule(lr){2-3}\cmidrule(lr){4-5}\cmidrule(lr){7-8}
Writer & TGC & SGC & TGC & SGC & Deliv. & Comm. & Hard & Final \\
\midrule
Reference-free writer & $\mathbf{84.5}$ & $\mathbf{75.4}$ & $57.8$ & $41.9$ & $86.8$ & $84.4$ & $68.6$ & $56.1$ \\
\oursrow \method{} (reference-informed) & $81.4$ & $69.6$ & $\mathbf{59.0}$ & $\mathbf{44.4}$ & $\mathbf{100.0}$ & $\mathbf{97.0}$ & $\mathbf{84.6}$ & $\mathbf{66.3}$ \\
\bottomrule
\end{tabular}
\end{table}

\subsection{Effect of a Smaller Teacher}
\label{sec:app-teacher}
Table~\ref{tab:app-teacher} tests whether the gains depend on the default Claude Sonnet 4.6 teacher by replacing it with the smaller Claude Haiku 4.5. We make this replacement in both teacher calls: the selector and the writer. Both runs start from Qwen3-4B-Instruct-2507 and use the same placement, rollout budget, verifier, and teacher instructions. 

The gain holds with the smaller teacher. Sonnet scores higher in seven of the eight columns, with its largest lead of $3.4$ points on TravelPlanner validation hard constraints and a $2.7$-point lead on Test-Challenge SGC. Haiku leads on Test-Normal SGC, at $70.0$ against $69.6$. With the Haiku teacher, \method{} still scores higher than every $4$B baseline in Table~\ref{tab:main} on all four AppWorld metrics and on TravelPlanner validation hard constraints and final success. The Haiku run keeps $10.5$ of the $13.2$-point gain that the Sonnet run has over GRPO on Test-Challenge SGC, and $30.6$ of the $32.1$-point gain in TravelPlanner validation final success.

Table~\ref{tab:app-teacher} also includes four open-weight teachers: GLM-4.7-Flash, gpt-oss-20b, gpt-oss-120b, and Qwen3-Next-80B. Only the teacher model changes in these runs. Every teacher scores above GRPO, by at least $7.3$ points on Test-Challenge SGC (GRPO: $31.2$) and $20.8$ points on TravelPlanner validation final success (GRPO: $34.2$). The small gpt-oss-20b teacher reaches $45.6$ on Test-Challenge SGC, about the same as the Sonnet teacher ($44.4$). The larger gpt-oss-120b reaches $47.4$. So \method{} does not depend on a closed-weight teacher.

\begin{table}[h]
\centering
\caption{Teacher ablation on Qwen3-4B-Instruct-2507 (pass@$4$, \%). The Haiku teacher replaces Sonnet in both the selector and the writer. Metrics as in Table~\ref{tab:main}. The open-weight rows change only the teacher model. Bold marks the best teacher in each column, and underline the second best.}
\label{tab:app-teacher}
\small
\setlength{\tabcolsep}{4pt}
\begin{tabular}{lcccccccc}
\toprule
 & \multicolumn{4}{c}{AppWorld} & \multicolumn{4}{c}{TravelPlanner validation} \\
\cmidrule(lr){2-5}\cmidrule(lr){6-9}
 & \multicolumn{2}{c}{Test-Normal} & \multicolumn{2}{c}{Test-Challenge} & & \multicolumn{2}{c}{constraint fraction} & \\
\cmidrule(lr){2-3}\cmidrule(lr){4-5}\cmidrule(lr){7-8}
Arm & TGC & SGC & TGC & SGC & Deliv. & Comm. & Hard & Final \\
\midrule
\multicolumn{9}{l}{\emph{Open-weight teachers}} \\
\quad GLM-4.7-Flash & $78.6$ & $65.2$ & $53.6$ & $38.5$ & $\mathbf{100.0}$ & $94.5$ & $77.8$ & $55.0$ \\
\quad gpt-oss-20b & $\mathbf{85.7}$ & $\mathbf{76.1}$ & $\underline{61.2}$ & $\underline{45.6}$ & $\mathbf{100.0}$ & $\underline{97.1}$ & $\underline{82.1}$ & $63.8$ \\
\quad gpt-oss-120b & $\underline{82.6}$ & $\underline{72.3}$ & $\mathbf{62.0}$ & $\mathbf{47.4}$ & $\mathbf{100.0}$ & $\mathbf{99.0}$ & $79.3$ & $\underline{66.2}$ \\
\quad Qwen3-Next-80B & $79.0$ & $67.9$ & $59.7$ & $43.0$ & $98.7$ & $96.9$ & $81.3$ & $64.4$ \\
\addlinespace[1.5pt]
\multicolumn{9}{l}{\emph{Closed-weight teachers}} \\
\oursrow \method{} (Sonnet teacher) & $81.4$ & $69.6$ & $59.0$ & $44.4$ & $\mathbf{100.0}$ & $97.0$ & $\mathbf{84.6}$ & $\mathbf{66.3}$ \\
Haiku teacher & $80.6$ & $70.0$ & $57.7$ & $41.7$ & $99.0$ & $96.6$ & $81.2$ & $64.8$ \\
\bottomrule
\end{tabular}
\end{table}

\section{Insight Examples and Rescue Rates}
\label{sec:app-qualitative}
We examine what the guidance says and how often guided retries rescue a dead group. For the ablation runs, Table~\ref{tab:app-mechanism} summarizes how long the insights are, how often guided retries rescue a dead group, and how often dead groups occur.

\paragraph{Paired insights address different errors.}
Figure~\ref{fig:insight-pair} shows two insights for a failed bill-splitting task. The agent divided the bill by the wrong number of people and sent money instead of requesting it. The global insight, placed before turn $1$, gives three rules and addresses the payment-direction error. The turn-level insight at turn $24$ of $30$ addresses the divisor, which the global rules omit. Neither excerpt names an API call, field, or answer value; the turn-level rule identifies who shares the bill without giving the divisor. The group was rescued.

\begin{figure}[h]
\centering
\begin{minipage}[t]{0.485\textwidth}
\vspace{0pt}%
\begin{tcolorbox}[title={Global insight, written before turn $1$},
  colframe=tzGrayLine, colback=tzGrayFill, coltitle=black, fonttitle=\small\bfseries,
  fontupper=\small, boxrule=0.5pt, boxsep=1mm, left=1.5mm, right=1.5mm, top=1mm, bottom=1mm]
Re-examine whether sending money to someone and requesting money from someone are the same
operation: the task specifies one of these and the agent is consistently doing the other.

\vspace{0.6mm}\textcolor{tzGrayLine}{\rule{\linewidth}{0.4pt}}\vspace{-0.6mm}

Re-check where the roommates' payment identifiers should come from; the agent keeps deriving them
from phone contacts, but a more authoritative source may already hold them.

\vspace{0.6mm}\textcolor{tzGrayLine}{\rule{\linewidth}{0.4pt}}\vspace{-0.6mm}

Confirm the actual current date and read the real bill amount from the appropriate source rather
than assuming which file represents last month.
\end{tcolorbox}
\end{minipage}
\hfill
\begin{minipage}[t]{0.485\textwidth}
\vspace{0pt}%
\begin{tcolorbox}[title={Turn-level insight, at turn $24$ of $30$},
  colframe=tzOurs, colback=tzBlueFill, coltitle=white, fonttitle=\small\bfseries,
  fontupper=\small, boxrule=0.5pt, boxsep=1mm, left=1.5mm, right=1.5mm, top=1mm, bottom=1mm]
The bill is shared equally among your roommates \emph{and you}: re-examine how many people the
total should be divided by before calculating each person's share.
\end{tcolorbox}
\end{minipage}
\caption{Paired insights for one failed AppWorld task at one step of a stacked run, condensed for readability. The excerpts address different errors, and the group was rescued.}
\label{fig:insight-pair}
\end{figure}

\paragraph{Six additional cases include two failed rescues.}
Table~\ref{tab:app-qualitative} shows six further cases. The excerpts identify missed procedures without naming an exact call, field, or answer value. Two groups remain unrescued. In the case at turn $7$, the insight points to ``other apps or data sources''. In the case at turn $3$, it refers to ``a different level of the data structure''. These cases illustrate that procedural guidance can leave the policy without a successful retry.

\begin{table}[h]
\centering
\caption{Six turn-level insights from one stacked AppWorld run on Qwen3-4B-Instruct-2507, ordered by restart turn and condensed for readability. ``$k$/turns'' gives the restart turn and the trajectory length. We chose rows to show both outcomes and a range of turns, so they do not give a rescue rate; Table~\ref{tab:app-mechanism} gives the measured rate.}
\label{tab:app-qualitative}
\small
\begin{tabular}{%
>{\raggedright\arraybackslash}p{0.066\linewidth}%
>{\raggedright\arraybackslash}p{0.296\linewidth}%
>{\raggedright\arraybackslash}p{0.395\linewidth}%
>{\raggedright\arraybackslash}p{0.105\linewidth}}
\toprule
$k$/turns & What the agent did wrong & Turn-level insight (condensed) & Outcome \\
\midrule
$3$/$8$
& Assumed that each song has its own like count; in this app, like counts belong to playlists, so
  every song showed zero likes and the maximum was arbitrary.
& The playlists you retrieved contain song identifiers, but check whether individual songs have
  their own like count, or whether the count you need belongs to a different level of the data
  structure.
& Not rescued \\
\addlinespace
$4$/$12$
& Read a play count from a field that the songs do not have, so the maximum defaulted to the first
  song in the album.
& The album's song data does not include play counts, so are you sure ``most listened to'' can be
  determined from what is visible in that response, or does the API offer a way to reach private
  statistics about songs?
& Rescued \\
\addlinespace
$6$/$7$
& Sorted ascending and read only the first page of results, so the highest play count was never
  seen.
& The sort direction prefix you choose decides whether the highest or the lowest value appears
  first: are you sorting to get the top result at the front of the list?
& Rescued \\
\addlinespace
$7$/$8$
& Found the supervisor's password API, decided that it did not apply to the phone app, and gave up.
& Before giving up, consider whether other apps or data sources already hold your roommates'
  identities and the bill amount, and whether you have checked every information store the task
  points to.
& Not rescued \\
\addlinespace
$8$/$9$
& Fetched every received transaction without filtering to the coworkers the task named.
& The task asks about money received from coworkers specifically: are you accounting for who the
  senders are, or treating all received transactions the same?
& Rescued \\
\addlinespace
$12$/$17$
& Summed every cable bill file it found, including the previous year's, without establishing what
  ``this year'' is.
& Before narrowing down the files, make sure you have identified which bills actually belong to
  ``this year'', rather than treating all available files the same regardless of their date.
& Rescued \\
\bottomrule
\end{tabular}
\end{table}

\paragraph{Group rescue and final success measure different outcomes.}
We measure group rescue from the training logs, which hold one entry per training step. Within each domain, we use the same early window of training for every arm. Runs that stopped inside this window contribute the steps they completed, and a few log entries are missing. 

Within each window, we sum group counts before computing the rates in Table~\ref{tab:app-mechanism}. \emph{Dead} divides the number of dead groups by the total number of initial groups. \emph{Rescued} divides the number of groups with a successful guided retry by the number that received usable guidance. In these windows, every dead group received usable guidance, so the rescue rate is the same whether we divide by dead groups or by guided groups.

The other columns describe insight length and the policy's later performance. \emph{Insight} is the mean insight length in estimated tokens (characters divided by four), measured on turn-level insights when an arm has them. The \method{} writer is asked to give guidance for each distinct wrong subgoal or slot (a field of a TravelPlanner plan, such as a meal, an attraction, or the accommodation). Among $930$ turn insights from three TravelPlanner runs, about half contain one rule and the rest two to four. \emph{Success} repeats each arm's reported score without guidance: Test-Challenge SGC on AppWorld and validation final success at pass@$4$ on TravelPlanner.

On AppWorld, the Global arm, which also strips the insight, rescues almost as many groups as \method{} ($52.6\%$ versus $53.3\%$). Yet its dead-group share is higher ($45.2\%$ versus $19.2\%$), and its Test-Challenge SGC is $30.9$ points lower. On TravelPlanner, every initial group in the Global arm is dead, and guidance rescues $7.6\%$ of them. So a successful guided retry does not by itself mean better performance when the policy acts without guidance.

Across the eight arms, the dead-group share has Spearman rank correlation $-0.98$ with success on AppWorld and $-0.95$ on TravelPlanner. The corresponding correlations between rescue rate and success are $-0.05$ and $0.83$. These are associations across eight arms whose training phases differ, not causes.

\begin{table}[h]
\centering
\caption{Logged ablation summaries using the training windows and pooled counts defined in the text. Dead, Rescued, and Success are percentages; Insight is estimated tokens. Success uses AppWorld Test-Challenge and TravelPlanner validation. }
\label{tab:app-mechanism}
\small
\setlength{\tabcolsep}{3pt}
\begin{tabular}{lcccccccc}
\toprule
 & \multicolumn{4}{c}{AppWorld} & \multicolumn{4}{c}{TravelPlanner} \\
\cmidrule(lr){2-5}\cmidrule(lr){6-9}
Arm & Dead & Rescued & Insight & Success & Dead & Rescued & Insight & Success \\
\midrule
\oursrow \method{} (ours)      & $19.2$ & $53.3$ & $60$  & $44.4$ & $55.1$  & $13.8$ & $452$ & $66.3$ \\
\addlinespace[1.5pt]
\multicolumn{9}{l}{\textbf{Placement (with stripping)}} \\
\quad Global                  & $45.2$ & $52.6$ & $274$ & $13.5$ & $100.0$ & $7.6$  & $622$ & $0.9$  \\
\quad Stacked                 & $36.2$ & $50.0$ & $64$  & $23.3$ & $58.4$  & $25.7$ & $381$ & $63.3$ \\
\addlinespace[1.5pt]
\multicolumn{9}{l}{\textbf{Restart turn}} \\
\quad Random turn             & $19.6$ & $47.4$ & $62$  & $43.1$ & $100.0$ & $2.4$  & $418$ & $0.4$  \\
\quad Midpoint turn           & $20.5$ & $47.3$ & $61$  & $42.9$ & $72.7$  & $9.9$  & $388$ & $53.6$ \\
\addlinespace[1.5pt]
\multicolumn{9}{l}{\textbf{Selector's view}} \\
\quad Trajectory only & $20.1$ & $48.7$ & $61$ & $43.2$ & $61.5$ & $16.8$ & $465$ & $65.7$ \\
\quad Trajectory + feedback + reference & $21.4$ & $52.6$ & $59$ & $35.6$ & $67.9$ & $11.4$ & $470$ & $61.7$ \\
\addlinespace[1.5pt]
\multicolumn{9}{l}{\textbf{Writer}} \\
\quad Reference-free writer   & $20.7$ & $41.3$ & $51$  & $41.9$ & $78.0$  & $3.5$  & $55$  & $56.1$ \\
\bottomrule
\end{tabular}
\end{table}

\paragraph{Rescue rates across selector configurations.}
Across the three selector configurations, rescue rates range from $48.7\%$ to $53.3\%$ on AppWorld and from $11.4\%$ to $16.8\%$ on TravelPlanner (Table~\ref{tab:app-mechanism}). Mean insight length barely changes across these configurations: $59$ to $61$ estimated tokens on AppWorld and $452$ to $470$ on TravelPlanner.

{\paragraph{Is it the position of the insight or its content?}
The placement runs of Table~\ref{tab:placement} change the position of the insight together with its content. To separate the two, we replay $200$ dead groups logged during the $4$B AppWorld run of \method{}. One fixed policy retries every group eight times under each condition, so the conditions differ only in what the retry receives. Table~\ref{tab:app-replay} gives the share of groups with at least one successful retry.

Moving the same insight text from the teacher-chosen turn into the system prompt (global placement) lowers the rescue rate from $27.5\%$ to $8.0\%$. A restart from the chosen turn without an insight rescues $4.5\%$, close to the $6.0\%$ of fresh attempts, so keeping the prefix alone does not explain the rescues. An insight that the policy writes itself, from the same inputs as the teacher's writer, rescues $11.6\%$. The teacher's insight at the teacher's turn rescues more than twice as many groups as any other condition.
}

\begin{table}[h]
\centering
\caption{Replay of $200$ logged AppWorld dead groups with the base Qwen3-4B-Instruct-2507 policy, eight retries per group and condition. Rescued is the share of groups with at least one successful retry (\%).}
\label{tab:app-replay}
\small
\begin{tabular}{lc}
\toprule
Retry from a dead group & Rescued \\
\midrule
Teacher insight at the teacher-chosen turn (\method{}) & $\mathbf{27.5}$ \\
Insight written by the policy itself, at the teacher-chosen turn & $11.6$ \\
Same teacher insight, placed in the prompt & $8.0$ \\
Fresh attempts, no insight & $6.0$ \\
Teacher-chosen turn, no insight & $4.5$ \\
\bottomrule
\end{tabular}
\end{table}

{\paragraph{Retries without a teacher.}
Table~\ref{tab:app-unguided} compares how often three kinds of retries rescue a dead group during $4$B training, over the same training steps as Table~\ref{tab:app-mechanism}. For GRPO, a group counts as dead when its first eight attempts fail, and the retries are its other eight unguided attempts. LTE retries with a summary of the policy's own failed attempts. Both rescue far fewer dead groups than the teacher-guided retries of \method{}. The gap is already present in the first $50$ steps, when all three policies are close to the base model. Guided retries rescue $42.7\%$ of AppWorld dead groups against $10.5\%$ for unguided ones, and $9.7\%$ against $0.1\%$ on TravelPlanner. More samples from the same policy alone, without any new information, rarely revive a dead group.
}

\begin{table}[h]
\centering
\caption{Share of dead groups rescued by retries during $4$B training (\%). GRPO and LTE retry without a teacher.}
\label{tab:app-unguided}
\small
\begin{tabular}{lcc}
\toprule
Retries of a dead group & AppWorld & TravelPlanner \\
\midrule
Eight extra unguided attempts (GRPO) & $13.9$ & $0.3$ \\
LTE retries & $10.7$ & $0.7$ \\
\method{} guided retries & $\mathbf{53.3}$ & $\mathbf{13.8}$ \\
\bottomrule
\end{tabular}
\end{table}

{\paragraph{How often stripping fails.}
Section~\ref{sec:method-loss} describes the fallback loss for a guided retry whose insight cannot be stripped, and Appendix~\ref{app:prompts} describes the check for copies of the insight that remain after stripping. Table~\ref{tab:app-strip-rates} reports how often each case occurs among the guided retries of the four reported runs. Stripping fails for at most $0.54\%$ of guided retries, and the copy check fires for at most $0.51\%$. No successful guided retry used the fallback loss. Removing every affected retry leaves the number of rescued dead groups unchanged in all four runs, so these cases do not change which groups receive a learning signal.
}

\begin{table}[h]
\centering
\caption{Stripping failures and remaining-copy flags as a share of guided retries (\%), up to the reported checkpoint of each run.}
\label{tab:app-strip-rates}
\small
\begin{tabular}{lcccc}
\toprule
 & \multicolumn{2}{c}{AppWorld} & \multicolumn{2}{c}{TravelPlanner} \\
\cmidrule(lr){2-3}\cmidrule(lr){4-5}
 & $4$B & $9$B & $4$B & $9$B \\
\midrule
Stripping failed (fallback loss used) & $0.54$ & $0.00$ & $0.05$ & $0.04$ \\
Remaining-copy check fired & $0.08$ & $0.39$ & $0.00$ & $0.51$ \\
\bottomrule
\end{tabular}
\end{table}

\section{\texorpdfstring{Additional Baseline Details}{Additional Baseline Details}}
\label{sec:app-sft-family}

This section describes the supervised baselines first, and then the teacher-free branching baselines (Appendix~\ref{sec:app-branching}). The supervised baselines in Table~\ref{tab:main} differ only in where their training data come from. Table~\ref{tab:app-sft-data} gives the collection and dataset sizes. Sampled arms use the same task pool, verifier, context length, and sampling settings as GRPO, and draw rollouts in groups of $16$. An \emph{accepted} rollout passes the full verifier. We select the supervised training epoch on the development split.

\begin{table}[h]
\centering
\caption{Collection and dataset sizes of the supervised baselines. Accepted counts rollouts that pass the verifier, with the share in parentheses. Rows counts training samples after filtering, deduplication, and a per-task cap; Tasks counts the tasks they cover. For $9$B TravelPlanner RFT-hinted, the dataset was built partway through collection, from a subset of the listed rollouts.}
\label{tab:app-sft-data}
\small
\begin{tabular}{llrrrrr}
\toprule
Domain & Arm & Scale & Rollouts & Accepted & Rows & Tasks \\
\midrule
AppWorld & SFT & $4$B & $0$ & --- & $90$ & $90$ \\
AppWorld & SFT & $9$B & $0$ & --- & $90$ & $90$ \\
AppWorld & RFT & $4$B & $6{,}000$ & $595$ ($9.9\%$) & $136$ & $40$ \\
AppWorld & RFT & $9$B & $6{,}000$ & $2{,}610$ ($43.5\%$) & $322$ & $83$ \\
AppWorld & RFT-hinted & $4$B & $6{,}816$ & $813$ ($11.9\%$) & $99$ & $39$ \\
AppWorld & RFT-hinted & $9$B & $6{,}912$ & $3{,}147$ ($45.5\%$) & $79$ & $21$ \\
\midrule
TravelPlanner & SFT & $4$B & $0$ & --- & $45$ & $45$ \\
TravelPlanner & SFT & $9$B & $0$ & --- & $45$ & $45$ \\
TravelPlanner & RFT & $4$B & $2{,}880$ & $1$ ($0.03\%$) & \multicolumn{2}{c}{not buildable} \\
TravelPlanner & RFT & $9$B & $2{,}880$ & $1$ ($0.03\%$) & \multicolumn{2}{c}{not buildable} \\
TravelPlanner & RFT-hinted & $4$B & $25{,}472$ & $226$ ($0.89\%$) & $94$ & $15$ \\
TravelPlanner & RFT-hinted & $9$B & $61{,}264$ & $146$ ($0.24\%$) & $62$ & $17$ \\
\bottomrule
\end{tabular}
\end{table}

\subsection{SFT on Reference Solutions}
SFT trains on the benchmark reference solutions, following the \texttt{SFT-GT} arm of \citet{chen2025loop}. On AppWorld, each statement of a reference program becomes one assistant turn, which gives $90$ samples with $4$ to $17$ turns each. The reference programs use helper routines and data that the agent cannot access, so we do not execute them. Instead, each turn receives a synthetic environment observation. TravelPlanner provides a reference plan for each query but no reference trajectory, so we construct one trajectory per plan: we derive the searches from the plan, record their real tool outputs, and end with the reference plan as the final answer. This gives $45$ samples, one per training query.

\subsection{RFT on Accepted Rollouts}
RFT samples rollouts from the untrained model and keeps the accepted ones, after removing duplicates and keeping at most the $4$ shortest per task. On TravelPlanner, $2{,}880$ rollouts give only one accepted trajectory at each scale, because final success requires every constraint to hold on the same plan. This is too little data to train on, so Table~\ref{tab:main} shows dashes for these arms.

\subsection{RFT-hinted}
For each dead group, RFT-hinted asks the teacher for an insight, collects new rollouts with it, and trains on the accepted ones after stripping the insight. It uses the same writer as \method{}. On TravelPlanner at $4$B, insights raise acceptance from $0.03\%$ to $0.89\%$. Higher acceptance does not always give more rows: hinted collection covers only dead groups, and the per-task cap ($4$ on AppWorld, $12$ on TravelPlanner) limits each task. On AppWorld at $9$B, for example, RFT-hinted keeps $79$ rows over $21$ tasks, while RFT keeps $322$ rows over $83$ tasks.

\subsection{Adding GRPO after Supervised Training}
For the $+$ GRPO arms, we start GRPO from the best supervised checkpoint and use the same RL setup as GRPO from the base model.

\subsection{\texorpdfstring{Teacher-free Branching Baselines}{Teacher-free Branching Baselines}}
\label{sec:app-branching}
\begin{figure}[h]
\centering
\includegraphics[width=\linewidth]{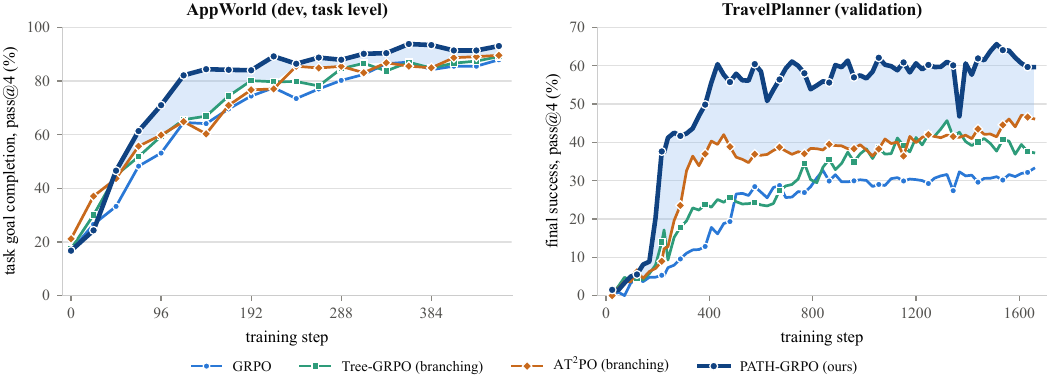}
\caption{Training-time evaluation at $4$B (pass@$4$) of \method{}, GRPO, and the teacher-free branching methods Tree-GRPO and AT$^2$PO, every $24$ steps: AppWorld dev task goal completion (left) and TravelPlanner validation final success (right). The shaded area marks the lead of \method{} over the better branching method.}
\label{fig:app-branching}
\end{figure}

{We compare \method{} with two teacher-free branching methods, Tree-GRPO~\citep{ji2025tree} and AT$^2$PO~\citep{zong2026at2po}, on AppWorld and TravelPlanner at $4$B. We implement both methods in our training stack and follow each paper's rules for branching, advantages, and the loss. All methods use the same policy, environment, verifier, and $16$ rollouts per task. Figure~\ref{fig:app-branching} shows the evaluation every $24$ steps. On AppWorld, the branching methods are ahead at step $24$, and from step $48$ onward \method{} scores above both at every evaluation. Its lead over the better branching method is largest at step $144$, at about $18$ points, and narrows to about $4$ points at step $456$, where every method scores above $87$ on this dev split. On the AppWorld test splits, both branching methods score below \method{} in all four columns of Table~\ref{tab:main}. On Test-Challenge SGC, AT$^2$PO reaches $35.7$ and Tree-GRPO reaches $29.5$, against $44.4$ for \method{}. On TravelPlanner, \method{} scores above both branching methods from step $144$ onward, and it reaches $30\%$ about $100$ steps earlier than AT$^2$PO. On the TravelPlanner test set, AT$^2$PO reaches $41.0$ and Tree-GRPO reaches $39.8$ final success, against $56.2$ for \method{} (Table~\ref{tab:main}).
}

\section{Training Dynamics}
\label{sec:app-learning-curves}
\begin{figure}[htbp]
\centering
\includegraphics[width=\linewidth]{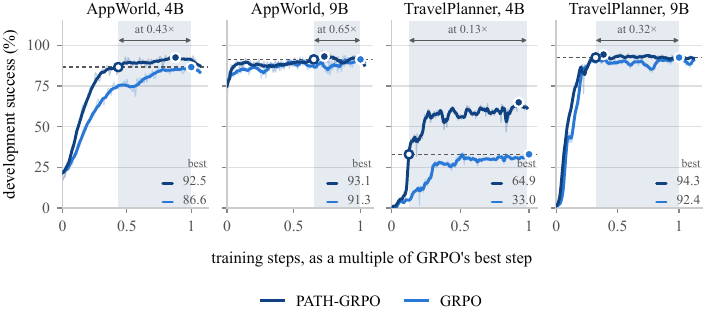}
\caption{Development learning curves at pass@$4$. Solid curves are centered moving averages over nine evaluation points, and faint lines show the raw data. Both curves in a panel end at the same step.}
\label{fig:timetopeak}
\end{figure}

Table~\ref{tab:main} shows how well each trained policy performs, and Figure~\ref{fig:timetopeak} shows when during training this performance is reached. We smooth the development scores with a centered average over nine evaluation points. The x-axis divides training steps by the step of GRPO's best smoothed score, so GRPO reaches its best at $1$. The dashed line marks that score, and the arrow shows where \method{} first reaches it. The corner block gives each method's best smoothed score.

On the smoothed curves, \method{} reaches GRPO's best score before GRPO does, in both domains and at both scales. It reaches that score after $13\%$ to $65\%$ of the training steps that GRPO needs.

\section{Teacher Cost}
\label{sec:app-cost}
We request guidance only for dead groups, so teacher use depends on how often they occur (Algorithm~\ref{alg:pathgrpo}). To measure that use, Table~\ref{tab:app-cost} covers the training of each reported model and uses every step with a logged policy token count. For teacher tokens, we sum the input and output usage returned by the API. For policy tokens, we count the non-padding tokens in the assembled training batch. The call total counts each request once. It excludes repeated API requests. The token totals, however, include them. The dead-group column describes a different quantity: the fraction of initial groups that are dead at the first step, before any guidance.

On AppWorld, teacher tokens equal $7.0\%$ of the policy tokens at $4$B and $0.2\%$ at $9$B. On TravelPlanner, they equal $28.9\%$ and $35.0\%$. These ratios compare token counts.

\begin{table}[h]
\centering
\caption{Teacher calls and tokens during the training of each reported model. Teacher tokens include input and output.  The final column is a token ratio, not a cost ratio.}
\label{tab:app-cost}
\small
\resizebox{\textwidth}{!}{%
\begin{tabular}{llccccc}
\toprule
Domain & Model & Dead groups at step $1$ & Steps with a call & Teacher calls & Teacher tokens & Teacher / policy tokens \\
\midrule
AppWorld      & 4B & $77.8\%$ & $40.1\%$ & $12{,}606$ & $172$M & $7.0\%$ \\
AppWorld      & 9B & $27.8\%$ & $3.1\%$ & $542$     & $7$M   & $0.2\%$ \\
TravelPlanner & 4B & $100\%$  & $52.5\%$ & $53{,}966$ & $898$M & $28.9\%$ \\
TravelPlanner & 9B & $93.3\%$ & $57.1\%$ & $19{,}910$ & $616$M & $35.0\%$ \\
\bottomrule
\end{tabular}%
}
\end{table}

\begin{figure}[h]
\centering
\includegraphics[width=\linewidth]{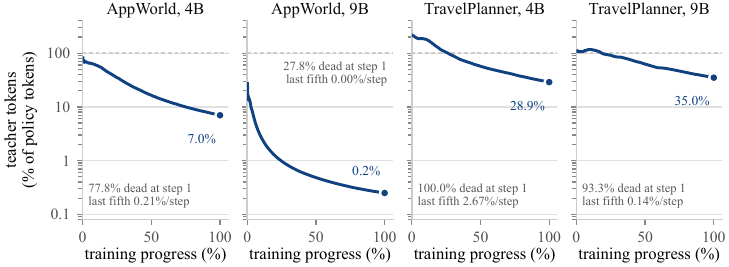}
\caption{Cumulative teacher tokens as a percentage of policy tokens during the training of each reported model. Endpoints match Table~\ref{tab:app-cost}; the dashed line marks equal token counts. Each panel also prints the share of dead groups at step $1$ and the mean per-step ratio over the last fifth of training.}
\label{fig:cost}
\end{figure}

Relative to policy tokens, teacher use is largest early in these runs (Figure~\ref{fig:cost}). As training continues, the cumulative ratio falls in all four settings: on AppWorld, by about one order of magnitude at $4$B and two at $9$B. Calls occur on $40\%$ of the AppWorld steps at $4$B and $3\%$ at $9$B. Over the last fifth of training, the mean per-step ratio is $0.21\%$ at $4$B and $0.00\%$ at $9$B. The teacher is called less often as fewer groups fail completely, but total teacher use still grows with training length.

On TravelPlanner, the teacher initially uses more tokens than the policy: the ratios start at $216\%$ at $4$B and $110\%$ at $9$B. At that stage, nearly every initial group is dead, and the teacher reads the failed trajectories when asked for guidance. This high early use keeps the cumulative ratios of $28.9\%$ and $35.0\%$ above the per-step ratios seen late in training.

Some API requests are sent several times. Including these repeats, the logs record $71{,}811$ API requests on AppWorld at $4$B and $2{,}530$ at $9$B, and $438{,}188$ and $270{,}678$ on TravelPlanner.  In all four runs, the steps with a teacher call are exactly the steps with usable guidance.

{\paragraph{Training-time overhead.}
The teacher is called only for dead groups, so the added time follows the share of dead groups. Table~\ref{tab:app-overhead} reports it for the four reported runs. The added time counts the teacher calls and the guided retries. It is largest in the first $50$ steps, when most groups are dead, and it falls as the policy improves. Over the whole run, guidance adds $0.7\%$ to $33.3\%$ to the training-step time.

The last two rows compare the two methods at equal wall-clock time, which includes the teacher calls and the guided retries. Each entry is the best development score that a method reaches within the training time of the shorter of the two runs. \method{} has the higher score in all four settings. A cheaper teacher lowers the cost further: the Haiku and open-weight teachers of Table~\ref{tab:app-teacher} keep most of the gain, and an open-weight teacher can be served locally.
}

\begin{table}[h]
\centering
\caption{Training-time overhead of guidance and development scores at equal wall-clock time. Development scores use the development split at pass@$4$ and are not comparable to Table~\ref{tab:main}.}
\label{tab:app-overhead}
\small
\setlength{\tabcolsep}{5pt}
\begin{tabular}{lcccc}
\toprule
 & \multicolumn{2}{c}{AppWorld} & \multicolumn{2}{c}{TravelPlanner} \\
\cmidrule(lr){2-3}\cmidrule(lr){4-5}
 & $4$B & $9$B & $4$B & $9$B \\
\midrule
Steps with a teacher call & $40\%$ & $3\%$ & $53\%$ & $57\%$ \\
Added time, first $50$ steps (share of their time) & $2.9$\,h ($45\%$) & $1.2$\,h ($13\%$) & $5.4$\,h ($59\%$) & $3.4$\,h ($32\%$) \\
Added time, whole run (share of step time) & $8.4\%$ & $0.7\%$ & $33.3\%$ & $22.0\%$ \\
Time per teacher request, median & $9.2$\,s & $6.8$\,s & $12.0$\,s & $8.9$\,s \\
\addlinespace[2pt]
Development score at equal time, \method{} & $\mathbf{91.8}$ & $\mathbf{92.9}$ & $\mathbf{61.2}$ & $\mathbf{94.3}$ \\
Development score at equal time, GRPO & $86.6$ & $91.3$ & $33.0$ & $92.4$ \\
\bottomrule
\end{tabular}
\end{table}

\section{General-Capability Regression}
\label{sec:app-regression}
To check whether TravelPlanner training changes other capabilities, we compare GRPO and \method{} policies with their untrained bases at both scales (Table~\ref{tab:app-regression}). We keep the harness, prompt format, and decoding settings fixed within each scale. GRPO is trained the same way but without insights, so it serves as a comparison. 

We test these capabilities with the public suites in Table~\ref{tab:app-suites}: knowledge, instruction following, math, code, and function calling. We run the first four suites with the \texttt{lm-evaluation-harness}~\citep{eval-harness}. For function calling, we use BFCL v4~\citep{patil2025bfcl} with its own harness. None of these suites is used for training.

\begin{table}[h]
\centering
\caption{Public regression suites for TravelPlanner-trained checkpoints.}
\label{tab:app-suites}
\small
\begin{tabular}{@{}ll@{}}
\toprule
Task & Capability tested \\
\midrule
\texttt{mmlu\_pro}~\citep{wang2024mmlupro}          & knowledge and STEM reasoning \\
\texttt{ifeval}~\citep{zhou2023instructionfollowing} & instruction following \\
\texttt{gsm8k}~\citep{cobbe2021training}            & grade-school math \\
\texttt{mbpp}~\citep{austin2021program}             & Python code generation \\
\texttt{bfcl-v4}~\citep{patil2025bfcl}              & function calling \\
\bottomrule
\end{tabular}
\end{table}

At $4$B, \method{} stays within a point of its base on instruction following, math, and code, gains $0.7$ on function calling, and loses $3.8$ on MMLU-Pro. Its five-suite mean change is $-0.3$, against GRPO's $-1.6$.

At $9$B, the mean changes are $+1.2$ for \method{} and $-2.1$ for GRPO. Single suites can still drop: the largest drops for \method{} are $3.8$ points on MMLU-Pro at $4$B and $3.7$ points on BFCL v4 at $9$B. GRPO's mean change is below that of \method{} at both scales.

\begin{table}[h]
\centering
\caption{General-capability results after TravelPlanner training (\%). GRPO is trained the same way without insights. $\Delta$ is the mean change from the untrained base over the five suites in Table~\ref{tab:app-suites}.}
\label{tab:app-regression}
\small
\resizebox{\textwidth}{!}{%
\begin{tabular}{llcccccc}
\toprule
Model & Checkpoint & MMLU-Pro & IFEval & GSM8K & MBPP & BFCL v4 & $\Delta$ vs base \\
\midrule
Qwen3-4B-Instruct-2507 & untrained base   & $67.5$ & $83.4$ & $91.5$ & $69.0$ & $35.2$ & --- \\
                  & GRPO             & $66.9$ & $83.7$ & $90.8$ & $64.2$ & $33.0$ & $-1.6$ \\
\oursrow         & \method{} (ours) & $63.7$ & $83.9$ & $92.3$ & $69.2$ & $35.9$ & $-0.3$ \\
\midrule
Qwen3.5-9B        & untrained base   & $75.9$ & $83.9$ & $95.5$ & $69.2$ & $48.4$ & --- \\
                  & GRPO             & $76.8$ & $85.2$ & $95.1$ & $56.4$ & $48.9$ & $-2.1$ \\
\oursrow         & \method{} (ours) & $76.3$ & $83.2$ & $94.7$ & $80.2$ & $44.7$ & $+1.2$ \\
\bottomrule
\end{tabular}%
}
\end{table}

\section{Training and Evaluation Protocol}
\label{sec:app-protocol}
Table~\ref{tab:training-settings} lists the reported RL settings. Policy sampling settings are shared by training and evaluation.  Appendix~\ref{sec:app-sft-family} gives the supervised collection and dataset sizes.

\begin{table}[h]
\centering
\caption{Reported training and evaluation settings. Shared entries apply to both domains. Rows that name a scale apply only to that model. Token limits apply to the policy. The temperature and top-$p$ values follow the decoding settings recommended by each model's official guidance.}
\label{tab:training-settings}
\small
\begin{tabular}{lcc}
\toprule
Setting & AppWorld & TravelPlanner \\
\midrule
Training tasks & $90$ & $45$ \\
Development split & $57$ & $180$ \\
Task batch / PPO batch & $18$ / $18$ & $15$ / $15$ \\
Maximum prompt tokens & $4096$ & $8192$ \\
Maximum response tokens & $32768$ & $32768$ \\
Maximum model context & $65536$ & $65536$ \\
Maximum turns & $50$ & $30$ \\
\midrule
Optimizer & \multicolumn{2}{c}{AdamW} \\
Learning rate & \multicolumn{2}{c}{$10^{-6}$} \\
PPO epochs per collected batch & \multicolumn{2}{c}{$1$} \\
Rollout group size & \multicolumn{2}{c}{$16$} \\
Shaping constant $\beta$ & \multicolumn{2}{c}{$0.1$} \\
PPO clip widths (lower / upper) & \multicolumn{2}{c}{$0.2$ / $0.28$} \\
Dual-clip bound $c$ & \multicolumn{2}{c}{$3$} \\
Entropy coefficient & \multicolumn{2}{c}{$0$} \\
$4$B temperature / top-$p$ & \multicolumn{2}{c}{$0.7$ / $0.8$} \\
$9$B temperature / top-$p$ & \multicolumn{2}{c}{$0.6$ / $0.95$} \\
Model type ($4$B / $9$B) & \multicolumn{2}{c}{instruct / thinking} \\
KL coefficient ($4$B / $9$B) & \multicolumn{2}{c}{$0$ / $10^{-3}$} \\
\bottomrule
\end{tabular}
\end{table}

\paragraph{Bootstrap estimation.}
We compute pass@$4$ with bootstrap resampling with replacement, using $1{,}000$ resamples with seed $42$ for each value. For a task $x$, let $\bar r_x$ be the mean reward over its $4$ attempts, that is, the fraction that succeed. The expected bootstrap pass@$4$ for this task is $b_x=1-(1-\bar r_x)^4$, which differs from the usual without-replacement pass@$k$ estimator. TGC averages $b_x$ over tasks, while SGC averages, over scenarios, the product of $b_x$ over the tasks in each scenario. For scenario success, we resample each task variant independently and then combine them. The variation across resamples is not variance across training seeds, and it is not a confidence interval for the difference between two methods.

{\paragraph{Standard pass@$4$.}
The main paper computes pass@$4$ with a bootstrap estimate. Table~\ref{tab:app-std-passk} adds the standard pass@$4$ for AppWorld Test-Challenge SGC and shows the two estimates side by side. Under the standard estimate, a task counts as solved when one of its first four sampled attempts succeeds, and a scenario counts only when each of its tasks is solved by at least one of its own four attempts. \method{} has the highest score at both scales under both estimates. It also scores above every placement variant of Table~\ref{tab:placement} under both estimates.
}

\begin{table}[h]
\centering
\caption{AppWorld Test-Challenge scenario goal completion (SGC, \%) under two pass@$4$ estimates. Standard is the empirical pass@$4$. Bootstrap is the estimate reported in Tables~\ref{tab:main} and~\ref{tab:placement}. The placement variants are $4$B runs.}
\label{tab:app-std-passk}
\small
\begin{tabular}{lcccc}
\toprule
 & \multicolumn{2}{c}{$4$B} & \multicolumn{2}{c}{$9$B} \\
\cmidrule(lr){2-3}\cmidrule(lr){4-5}
 & Standard & Bootstrap & Standard & Bootstrap \\
\midrule
GRPO & $32.4$ & $31.2$ & $71.2$ & $66.2$ \\
LTE & $32.4$ & $30.5$ & $70.5$ & $68.7$ \\
NuRL & $44.6$ & $40.2$ & $70.5$ & $73.3$ \\
\method{} & $\mathbf{46.0}$ & $\mathbf{44.4}$ & $\mathbf{76.3}$ & $\mathbf{75.4}$ \\
\addlinespace[2pt]
\multicolumn{5}{l}{\emph{Placement variants (Table~\ref{tab:placement})}} \\
\quad Global & $15.8$ & $13.5$ & -- & -- \\
\quad Stacked & $26.6$ & $23.3$ & -- & -- \\
\quad Random turn & $44.6$ & $43.1$ & -- & -- \\
\bottomrule
\end{tabular}
\end{table}

\paragraph{Scoring TravelPlanner validation plans.}
TravelPlanner~\citep{xie2024travelplanner} checks three things. Delivery checks that the agent returns a final plan instead of looping, failing, or reaching the turn limit. The eight commonsense constraints check that the plan stays within the sandbox data, has complete information, keeps each day's activities in that day's city, follows a reasonable city route, repeats no restaurant or attraction, uses non-conflicting transport, and meets minimum-night stays. The hard constraints are the user's explicit needs in the query: budget, room rule, room type, cuisine, and transportation. Missing or unparseable plans receive zero delivery and constraint scores. The commonsense score is the fraction of the checker's commonsense checks that the plan passes. The checker scores hard constraints only for plans that pass the presence and sandbox-validity checks, and gives other plans a hard score of zero. It skips hard constraints that do not apply to the query. A valid plan with no applicable hard constraint therefore scores one, and a checker exception scores zero. Final success requires all commonsense and applicable hard checks on the same plan. For each query and metric, pass@$4$ is the average, over bootstrap resamples of four attempts, of the best score in each resample. So the best score in one column can come from a different attempt than in another column.

\paragraph{TravelPlanner leaderboard test.}
The $1{,}000$-query test split does not release its constraint annotations, so we submit one plan per query to the official leaderboard.\footnote{\url{https://huggingface.co/spaces/osunlp/TravelPlannerLeaderboard}} The leaderboard counts the plans that satisfy all applicable commonsense and hard constraints and divides by $1{,}000$. It also returns constraint summaries by difficulty and trip length, but not the result of each query, which pass@$4$ needs. We therefore report test final success at pass@$1$, without bootstrapping. 

\paragraph{Deterministic LTE adaptation.}
For each failed attempt, the LTE adaptation builds a short digest: the exit reason, the submitted answer or last action, and the end of the final observation. On AppWorld the answer is the task-completion answer, when present; on TravelPlanner it is the submitted plan. We remove duplicate digests. The global guidance text then contains the digests, an instruction to be more concise if attempts were truncated, or both. This adaptation reads no reference solution or failed-check descriptions and makes no teacher call. It builds groups and strips this text in the same way as \method{}.

\section{Formal Analysis: When Guidance Raises the Success Probability}
\label{sec:app-proof}

We ask when guidance increases the probability of sampling a successful completion. We compare each guided rollout with an unaided rollout from the same starting context, and we give sufficient conditions for an increase. This analysis is related to the sampling analysis of LTE~\citep{tang2025lte}. These conditions describe how the sampling distributions would need to behave.

We fix the policy. We also condition on three things: the initial dead group $G(x)$ of size $K/2$, the restart turns, and the teacher outputs that were actually produced. We denote this information by $\mathcal{F}$. The second half of the group consists of $K/2$ appended rows. For appended row $j$, let $\xi_j$ be its starting context: $\xi_j=x$ under global placement and $\xi_j=(x,\omega_{j,<k_j})$ under turn-level or stacked placement. Here $\omega_{j,<k_j}=(a_{j,1},u_{j,1},\dots,a_{j,k_j-1},u_{j,k_j-1})$ is the prefix that the retry keeps: the actions and observations before turn $k_j$. Global placement uses the injection operator $[x;h_g]$ defined in Section~\ref{sec:method-placement}. Under stacked placement, the row receives both the global insight $h_g$ and its turn-level insight $h_j$, and the prefix stays fixed.

Let $P_j$ be the distribution over completions from $\xi_j$ without guidance, let $Q_j$ be the distribution with guidance, and let $\mathcal{C}_j$ be the set of correct completions from that context. A completion includes regenerated actions, environment observations, and termination. To compare the two distributions, consider the action probabilities at each regenerated turn $s$. Write these as $p_{j,s}(a_s\mid S_s)$ and $q_{j,s}(a_s\mid S_s,g_j)$, where $S_s=(\xi_j,a_{<s}^{\mathrm{new}},u_{<s}^{\mathrm{new}})$ contains the interleaved history since the restart. Here $g_j$ is the guidance that row $j$ receives: $g_j=h_g$ under global placement, $g_j=h_j$ under turn-level placement, and $g_j=(h_g,h_j)$ under stacked placement.

\textbf{Assumptions.}
For each appended row with usable guidance:
\begin{enumerate}
  \item[(A1)] \emph{No decrease on correct paths.} On every correct completion with positive $P_j$ probability, every regenerated action satisfies $q_{j,s}(a_s\mid S_s,g_j)\ge p_{j,s}(a_s\mid S_s)$. At least one regenerated action on one such completion satisfies a strict inequality.
  \item[(A2)] \emph{Reachability.} $P_j(\mathcal{C}_j)>0$. For a row that restarts at turn $k_j$, a correct continuation of the retained prefix must be possible within the remaining budget.
  \item[(A3)] \emph{Common environment and regularity.} The guided and unaided distributions share three things: given $\xi_j$, the same distribution of starting environment states; at corresponding histories, the same environment transitions; and the same stopping and budget rules. Insights affect the policy's actions, not the environment directly. The set of complete trajectories is finite or countable, and the unaided probabilities in the ratios of the proof are positive on the paths we consider.
\end{enumerate}

\begin{proposition}[Conditional sampling gain]
Under (A1)--(A3), row $j$ has guided success probability $q_j=Q_j(\mathcal{C}_j)$ strictly larger than $p_j=P_j(\mathcal{C}_j)>0$. This comparison holds separately for global, turn-level, and stacked placement, using each row's own starting context. Suppose at least one appended row has usable guidance and every such row satisfies these assumptions. We append $K'=K/2$ rows and use a fresh unguided rollout wherever guidance is unavailable. Then
\[
\mathbb{E}\!\left[\#\{\text{correct rows in }G^+(x)\}\mid\mathcal{F}\right]
=\sum_{j=1}^{K'}q_j
>\sum_{j=1}^{K'}p_j.
\]
For an unguided fallback, set $Q_j=P_j=\pi_\theta(\cdot\mid x)$, so $q_j=p_j$.
\end{proposition}

\begin{proof}
Let $s_j=1$ for a fresh global rollout and $s_j=k_j$ for a resumed rollout. For any correct completion $\sigma=(a_{s_j},u_{s_j},\dots,a_n,u_n)$ with $P_j(\sigma)>0$, we can factor each probability into action terms and environment terms:
\[
\frac{Q_j(\sigma)}{P_j(\sigma)}
=\prod_{s=s_j}^{n}
\frac{q_{j,s}(a_s\mid S_s,g_j)\,E_j(u_s\mid S_s,a_s)}
     {p_{j,s}(a_s\mid S_s)\,E_j(u_s\mid S_s,a_s)}
=\prod_{s=s_j}^{n}\frac{q_{j,s}(a_s\mid S_s,g_j)}{p_{j,s}(a_s\mid S_s)}
\ge1.
\]
The environment factors $E_j$ cancel by (A3). The inequality follows from (A1), and it is strict on at least one correct completion that has positive probability. Summing over all correct completions with $P_j(\sigma)>0$ gives
\[
Q_j(\mathcal{C}_j)
\ge\sum_{\substack{\sigma\in\mathcal{C}_j\\P_j(\sigma)>0}}Q_j(\sigma)
>\sum_{\substack{\sigma\in\mathcal{C}_j\\P_j(\sigma)>0}}P_j(\sigma)
=P_j(\mathcal{C}_j)>0.
\]
The last inequality uses (A2). The same calculation applies to a full trajectory and to a suffix after a retained prefix. It also applies to stacked guidance. The initial group has no correct rows. By linearity of expectation, the expected number of correct rows in $G^+(x)$ is therefore the sum over the appended rows. Each appended row with usable guidance adds a strict increase, and each unguided fallback row has the same success probability as the unaided draw it is compared with. This use of linearity does not require independence between rows.
\end{proof}

\paragraph{Scope.}
These sufficient conditions are strong. An insight can help on average even if it lowers the probability of some action on some correct path. A chosen restart turn also need not leave a correct continuation possible, as (A2) requires. For example, a returned turn of $0$ or $1$ is raised to $2$, so the retry keeps the first turn and any irreversible error in it. The environment comparison in (A3) also requires replay to restore a state that matches the retained observations; keeping their text alone does not ensure this.

The proposition concerns sampling probabilities, so it cannot predict how many dead groups a given run will rescue. It does not rank the placements, and it says nothing about tasks where the unaided policy never succeeds. It also does not guarantee that the update has a nonzero gradient, or that the policy improves after training. A sampled success next to the retained failures gives the group reward variance, but masks, clipping, probability floors, and gradient cancellation can still affect the update. Stripping and its fallback act on that later update, after sampling has finished.

\section{Additional Related Work}
\label{sec:app-related}

\paragraph{Other GRPO modifications.}
Dr.~GRPO~\citep{liu2025drgrpo} changes reward and length normalization, DAPO~\citep{yu2025dapo} also uses asymmetric clipping, and HINT~\citep{wang2025hint} uses abstract meta-hints. These approaches change different parts of the training process. Our main comparisons focus on where teacher guidance is placed and whether it stays in the inputs to the update.

\paragraph{Self-distillation and token-level credit.}
Extra information can guide the learning signal as well as the sampled trajectory. SDPO~\citep{hubotter2026sdpo} trains a student to match the token predictions that a model makes when it sees feedback. Path-conditioned self-distillation~\citep{li2026pathcond} assigns credit to individual tokens in single-turn reasoning. SDAR~\citep{lu2026sdar}, ADRS~\citep{zhang2026adrs}, AgentOPSD~\citep{wang2026agentopsd}, and SSPO~\citep{wu2026sspo} use different ways to score tokens or steps. GRSD~\citep{zheng2026grsd} additionally trains reflection, while Skill-SD~\citep{wang2026skillsd} summarizes trajectories into skills. These methods differ in the information their teachers receive and how those teachers are updated. Most of these methods change the training signal. Guided retries instead change the interaction itself, and \method{} then removes the insight from the signal.

\paragraph{Branching, rollout allocation, and process rewards.}
Tree-GRPO~\citep{ji2025tree} replaces independent rollouts with a tree search over agent steps and computes group advantages within and across trees. BPO~\citep{he2026branching} snapshots the sandbox at high-entropy steps of one trajectory and compares sibling branches. TRACE~\citep{zou2026trace} allocates the rollout budget across prompts and across the prefixes of their rollouts. It notes that a group in which every rollout fails, or every rollout succeeds, gives no gradient. AT$^2$PO~\citep{zong2026at2po} expands a turn-level tree at high-entropy turns, assigns credit per turn, and applies importance sampling and clipping per turn. VinePPO~\citep{kazemnejad2024vineppo} estimates values with Monte Carlo rollouts from intermediate reasoning steps. When every current response to a prompt is wrong, AR3PO~\citep{zhang2025improving} reuses a correct response from an earlier training step. This helps only after the policy has solved the prompt once. All of these methods sample from the policy alone, without a teacher or a reference solution. Our unguided retries (Table~\ref{tab:app-unguided}) and the insight-free rows of Table~\ref{tab:app-replay} test this setting, and they rescue few dead groups.

Process-reward methods instead change the reward. StepSearch~\citep{zheng2025stepsearch} rewards a search step when its retrieved documents match the gold documents of the sub-questions better than earlier steps did, and it penalizes repeated retrievals. IGPO~\citep{wang2025information} rewards each turn by how much it raises the policy's probability of the ground-truth answer. So every sample contributes, even when no rollout is correct. Both signals need gold references: StepSearch needs gold documents for each sub-question, and IGPO needs one ground-truth answer. AppWorld judges a task by tests on the final app state, and TravelPlanner accepts many valid plans, so neither task provides gold documents or one answer string. Both kinds of method use gold supervision, and they differ in how they use it. A process reward turns gold information into a reward for the steps of the policy's own attempts, which gives a learning signal even when no attempt succeeds. \method{} instead turns the reference solution into an insight that changes the retry, so the retry can succeed and the normal verifier rewards it. The two uses are complementary: where gold step information exists, a process reward can be added on top of guided retries.

\paragraph{Self-training and agent RL.}
Other approaches improve a model by generating data and then learning from it. ReST~\citep{gulcehre2023rest} alternates generation with offline training on filtered outputs. Distillation instead trains a student to match a teacher's predictions on fixed inputs or inputs generated by the student~\citep{hinton2015distillation,agarwal2023onpolicy}. For interactive agents, LOOP~\citep{chen2025loop}, WebRL~\citep{qi2025webrl}, and Search-R1~\citep{jin2025searchr1} combine reinforcement learning with different rewards and data-collection procedures. SWE-RL~\citep{wei2025swerl} trains a model to generate patches. SWEET-RL~\citep{zhou2025sweetrl} uses privileged information to learn how to assign credit to turns in collaborative tasks. ArCHer~\citep{zhou2024archer} uses hierarchical actor-critic learning. These methods were trained in different settings, so our matched baselines (Section~\ref{sec:setup}) are instead adapted and run on our own task pools. Appendix~\ref{sec:app-published} separately compares our AppWorld results with published systems.

\begingroup
\raggedbottom
\definecolor{promptSys}{HTML}{104281}\definecolor{promptSysTint}{HTML}{EAF1FA}
\definecolor{promptUser}{HTML}{9A4A1F}\definecolor{promptUserTint}{HTML}{FBEEE5}
\definecolor{promptBody}{HTML}{F7F7F7}
\tcbset{promptbase/.style={enhanced, breakable, enforce breakable, pad at break*=0mm, before skip=6pt, after skip=8pt,
  colback=promptBody, boxrule=0.5pt, arc=1pt, left=7pt, right=7pt, top=5pt, bottom=5pt,
  toptitle=2.5pt, bottomtitle=2.5pt, left*=7pt, fonttitle=\small\bfseries},
  sysprompt/.style={promptbase, colframe=promptSys, colbacktitle=promptSysTint, coltitle=promptSys},
  userprompt/.style={promptbase, colframe=promptUser, colbacktitle=promptUserTint, coltitle=promptUser}}
\newcommand{\promptph}[1]{\textcolor{tzOurs}{#1}}
\section{Prompts}
\label{app:prompts}
For each turn-level retry in a dead group, the teacher makes two separate calls (Section~\ref{sec:method-insight}). The selector chooses a restart turn $k$ from the failed attempt and the verifier feedback. The writer then uses the reference solution to write an insight for that turn. We use the same selector and writer settings in both domains and at both model scales. On TravelPlanner, both calls also receive the candidate pool.

The selector prompts and the user messages below are \emph{abridged}. Bold text marks instructions we highlight, and blue terms in double brackets are placeholders. Blue boxes are system prompts, and orange boxes are user messages. The prompts call the insight a hint and the reference solution the gold solution. The two writer boxes are excerpts of the writer's system prompts. For readability, we split them into paragraphs and bullets and bold two key instructions, without changing what they ask.

\subsection{Turn Selection}
\label{app:prompt-kselect}
To choose where the policy should try again, the selector receives the task, the failed trajectory, its exit reason, and the descriptions of the failed checks. It does not receive the reference solution (Table~\ref{tab:app-kground}). We ask it to find the commitment that caused the failures, and to choose a turn after any useful exploration, so that the retry keeps that exploration. The policy will replay those earlier turns before regenerating the restart turn and the rest of the trajectory (Section~\ref{sec:method-placement}).

The selector returns a turn number, a short reason, and a confidence level. The prompt calls the restart turn \texttt{DIVERGENT\_TURN}, and the value $0$ means that the selector found no single turn that caused the failure. In our runs, the implementation maps $0$, $1$, and non-integer answers to turn $2$, caps larger answers at the last turn, and accepts every confidence level. So every retry keeps the first turn. The Random turn ablation instead draws the restart turn uniformly at random, and the Midpoint turn ablation uses the middle turn of the failed trajectory. A trajectory receives no turn-level insight if it has fewer than two turns or if its selector call fails. When guidance is unavailable, we replace the retry with a fresh unguided rollout, so the budget stays the same.

The two selector prompts follow one template: the same role, the same definition of a commitment, the same backward search from the failed checks, and the same output format. They differ only where the environments differ. In AppWorld, the agent commits through code actions, while in TravelPlanner it commits through search, city, and transport choices. The TravelPlanner prompt therefore adds two rules that exist only for plans: an error in assembling already-gathered data points to the submit turn, and a city choice counts only if that city cannot satisfy the failed checks.

\begin{tcolorbox}[sysprompt, title={Selector: system prompt (AppWorld, abridged)}]
{\footnotesize
\begin{Verbatim}[breaklines,breaksymbol=,breakindent=0pt,baselinestretch=1.08,commandchars=\\\{\}]
You are a failure analyst reviewing a student AI agent's FAILED attempt at a task. The agent interacted with apps through a Python REPL over multiple numbered turns.

You are shown how the attempt ended and which grading checks it FAILED, with descriptions. \textbf{You do NOT have the correct solution.} Use only the failed-check descriptions and the trajectory itself.

Your task: identify the SINGLE turn where the agent made the commitment that caused those failures. \textbf{A commitment is an action or decision that locked the agent onto a path where the failed checks CANNOT be satisfied, no matter what it does afterward.}

- Work backward from the failed checks. For each failure ask which action, or which MISSING action, made this check impossible to pass, then find the turn that performed or omitted that action.
- \textbf{Do not pick an early turn just for safety.} If valid, reusable exploration exists before the commitment, the commitment turn is AFTER that exploration. Think of it as: which turn should you cut so that everything BEFORE it is still on a viable path?
- \textbf{Conversely, do not default to the last turn.} If missing information is what fails the grading, the divergent turn is where the agent should have gathered that information but did something else.

Output EXACTLY these three lines, nothing else:
DIVERGENT_TURN: <integer turn number, or 0 if no single divergence point>
REASON: <one short line explaining what that turn committed to that broke the checks>
CONFIDENCE: <high|medium|low>
\end{Verbatim}
}
\end{tcolorbox}

\begin{tcolorbox}[sysprompt, title={Selector: system prompt (TravelPlanner, abridged)}]
{\footnotesize
\begin{Verbatim}[breaklines,breaksymbol=,breakindent=0pt,baselinestretch=1.08,commandchars=\\\{\}]
You are a failure analyst reviewing a student AI agent's FAILED travel-planning attempt. The agent used search tools over multiple numbered turns to gather trip information, then submitted a final JSON itinerary that FAILED specific constraint checks.

You are shown the constraint checks the itinerary FAILED and the candidate data pool the agent could have searched. \textbf{You do NOT have the correct answer.} Use only this evidence and the trajectory itself.

Your task: identify the SINGLE turn where the agent made the commitment that caused those failures. \textbf{A commitment is a search decision or city/transport choice that locked the agent onto a path where the failed constraints CANNOT be satisfied}, no matter how well it assembles the plan afterward.

- Work backward from the failed checks: which gathered datum (or missing datum) makes each check impossible to pass? Then find the turn that introduced or omitted that datum.
- \textbf{Distinguish a BAD COMMITMENT from a BAD ASSEMBLY.} If every needed datum is already gathered and the final write used a wrong row, repeated an item, or formatted it incorrectly, the divergent turn is the assembly/submit turn itself.
- \textbf{Do not pick an early turn just for safety}, and \textbf{do not default to the last turn}.
- \textbf{A city choice is divergent only if that city is PROVABLY unable to satisfy the failed checks} (check the pool for valid lodging, food, and attractions).

Output EXACTLY these three lines, nothing else:
DIVERGENT_TURN: <integer turn number, or 0 if no single divergence point>
REASON: <one short line explaining what that turn committed to that broke the checks>
CONFIDENCE: <high|medium|low>
\end{Verbatim}
}
\end{tcolorbox}

\begin{tcolorbox}[userprompt, title={Selector: user message (AppWorld, abridged)}]
{\footnotesize
\begin{Verbatim}[breaklines,breaksymbol=,breakindent=0pt,baselinestretch=1.08,commandchars=\\\{\}]
How this attempt failed (for your diagnosis - do not repeat this back to the agent):

- Outcome: \promptph{[[EXIT_REASON]]}.
- Passed \promptph{[[N_PASS]]} of \promptph{[[N_TESTS]]} of the task's grading checks.
- Grading checks it FAILED (use to locate the misconception; do NOT repeat or name the target):
    - \promptph{[[FAILED CHECK]]}  ...

The agent's attempt had \promptph{[[N_TURNS]]} numbered turns. Here is the transcript:

\promptph{[[NUMBERED TRANSCRIPT]]}

Now identify the first divergent turn. Output the three lines exactly as instructed.
\end{Verbatim}
}
\end{tcolorbox}

\subsection{Insight Generation}
\label{app:prompt-hintgen}
Once a restart turn is chosen, the writer receives the failure evidence (the exit reason and the failed checks), the transcript with turn $k$ marked, and the reference solution. From the reference, the writer learns the intended result. We ask it to turn this result into a precise selection or procedure rule for each wrong subgoal or slot. Each rule should tell the policy what to inspect or compare in its own observations so that it can identify the correct result. The guidance must be usable at turn $k$, so it must not mention the final grading result.

To keep the guidance procedural, the AppWorld prompt forbids three kinds of literals: names of APIs, functions, methods, fields, and arguments; answer values; and calls or filters that the policy could copy. The TravelPlanner prompt forbids literal venue names, transport cities, prices, and exact room-type strings. It still allows guidance about how transport is structured. As with the selector, both writer prompts follow one template: read the reference, give one line per wrong subgoal or slot, and state a rule for finding the right result without naming it. Only the domain vocabulary changes, namely what counts as a literal and, for TravelPlanner, what a valid transport plan looks like. 

\begin{tcolorbox}[sysprompt, title={Writer: system prompt, AppWorld (excerpt)}]
\begin{Verbatim}[fontsize=\footnotesize,breaklines,breaksymbol=,breakindent=0pt,baselinestretch=1.08,commandchars=\\\{\}]
You are ALSO shown the REFERENCE (GOLD) SOLUTION, so you KNOW the correct API and value for each subgoal that is (about to be) wrong. Use that knowledge ONLY to sharpen your hint.

At turn k, for each wrong subgoal, give one line:
- WHAT is wrong (which subgoal, which constraint/step it breaks), and
- a tight SELECTION / PROCEDURE RULE that uniquely determines the right result from the agent's OWN REPL: the exact search or inspection to run, and the exact filter/comparison/check to apply to its own output, so only one option survives.

\textbf{NEVER name the literal}: no API/function/method name, no field/argument name, no answer value, no copy-pasteable call or filter. \textbf{Say HOW to find it, not WHAT it is.} If a rule does not narrow to one option, add the qualifier/subset/ordering constraint the task states that disambiguates.

Write in the SECOND PERSON, present/imperative ("re-list them and match ...", "before you submit, re-read the task sentence and confirm every qualifier was applied"). Never a third-person post-mortem, no turn numbers, no "the agent". Keep it consumable at turn k (no mention of the final grading).

Naming a gold API/field/value is the worst leak: the hint is stripped at inference, so it teaches the policy nothing and only distorts training.
\end{Verbatim}
\end{tcolorbox}

\begin{tcolorbox}[sysprompt, title={Writer: system prompt, TravelPlanner (excerpt)}]
\begin{Verbatim}[fontsize=\footnotesize,breaklines,breaksymbol=,breakindent=0pt,baselinestretch=1.08,commandchars=\\\{\}]
This agent executes a correct plan but cannot fix a vague nudge. You are shown the gold plan and the searched pool, so you KNOW the correct choice for each thing that is (about to be) wrong. Use that knowledge ONLY to sharpen your hint.

At turn k, for each wrong slot, give one line:
- WHAT is wrong (which slot, which constraint it breaks), and
- a tight SELECTION RULE that uniquely lands on the right value from the agent's OWN search: the exact search to run and the exact filter/comparison, so only one option survives.

\textbf{NEVER name the literal value}: no restaurant/attraction/hotel name, no transport city, no price, no exact room-type string. \textbf{Say HOW to pick it, not WHAT it is.} If a rule does not narrow to one option, add the budget/diversity/house-rule filter that disambiguates.

Keep the transport structure correct: one leg per transition, a closed circle if required, consistent modes, and each leg's origin = the previous destination. Keep it consumable at turn k (no mention of the final grading).
\end{Verbatim}
\end{tcolorbox}

\begin{tcolorbox}[userprompt, title={Writer: user message (AppWorld, abridged)}]
{\footnotesize
\begin{Verbatim}[breaklines,breaksymbol=,breakindent=0pt,baselinestretch=1.08,commandchars=\\\{\}]
How the whole attempt ended (context for diagnosing turn k - the hint must still be consumable at turn k and must NOT mention the outcome or that a check failed):

- Outcome: \promptph{[[EXIT_REASON]]}.
- Passed \promptph{[[N_PASS]]} of \promptph{[[N_TESTS]]} of the task's grading checks.
- Grading checks it FAILED: \promptph{[[FAILED CHECK]]}  ...

The reference (GOLD) solution for this task (grounding for locating where turn k diverged; \textbf{do NOT name, quote or paraphrase any API, field, value or step from it in your hint}):

\promptph{[[REFERENCE SOLUTION]]}

Here is the full failed transcript. The agent will resume and regenerate from turn \promptph{[[K]]} (marked below).

\promptph{[[MARKED TRANSCRIPT]]}

Write the hints for the agent as it is about to write turn \promptph{[[K]]}: one short line per DISTINCT wrong assumption you found at turn \promptph{[[K]]}, as many as there genuinely are and no more. Often that is one. \textbf{Every line must name a MISCONCEPTION, never an API, field or value from the gold, and be consumable at turn \promptph{[[K]]}.}
\end{Verbatim}
}
\end{tcolorbox}

After the retry, we strip the insight (Section~\ref{sec:method-loss}). A strip check then looks for remaining copies: the global insight in the prompt and the turn-level insight in the response, by exact text match or by matching a run of its tokens. It logs these matches but does not reject trajectories, and it does not detect paraphrases.

\par\clearpage
\endgroup

\end{document}